\documentclass[journal]{vgtc}                          %
\PassOptionsToPackage{svgnames}{xcolor} %
\graphicspath{{figures/}{pictures/}{images/}{./}{../}} %
\makeatletter
\def\input@path{{../}} %
\makeatother

\usepackage{times}                     %
\usepackage{tabu}                      %
\usepackage{booktabs}                  %
\usepackage{lipsum}                    %
\usepackage{mwe}                       %
\usepackage{amsmath, amsfonts, amssymb, amsthm}
\usepackage{todonotes}
\usepackage{multirow,makecell}
\usepackage{subfiles} %
\usepackage{xr} %
\newcommand{\combinedcompilation}{} %
\ifdefined\combinedcompilation\else
\fi

\newtheorem{theorem}{Theorem}
\newtheorem{proposition}[theorem]{Proposition}
\newtheorem{lemma}[theorem]{Lemma}
\newtheorem{corollary}[theorem]{Corollary}
\theoremstyle{remark}

\theoremstyle{definition}

\newcommand{\R}{\mathbb{R}}
\newcommand{\Z}{\mathbb{Z}}

\newcommand{\Var}{\text{Var}}
\newcommand{\sign}{\text{sign}}

\newcommand{\sgd}{$s\_gd2$}
\newcommand{\chen}{\textit{It's a Wrap}}
\newcommand{\tmds}{\textit{TorusMDS}}

\newcommand{\spectral}{\textit{TLE}}
\newcommand{\smarttmds}{\textit{TorusMDS*}}
\newcommand{\randtmds}{\textit{TorusMDS}}
\newcommand{\paralleltmds}{\textit{TorusMDS--P}}
\newcommand{\partmds}{\textit{TorusMDS--P}}

\DeclareMathOperator{\Rel}{Rel}
\newcommand{\Lat}{\Lambda}
\newcommand{\ip}[2]{\langle #1, #2\rangle}

\newcommand{\rev}[1]{{#1}}

\usepackage{cite}
\usepackage{paralist}

\usepackage{mathptmx}                  %

\onlineid{1204}

\vgtccategory{Technique}

\vgtcinsertpkg

\title{Toroidal Graph Drawing by Stochastic Gradient Descent}

\author{Jacob Miller \and Timo Brand \and Sebastian Damrich \and Stephen Kobourov}

\authorfooter{Jacob Miller, Timo Brand, and Stephen Kobourov are with the Technical University of Munich. email: firstname.lastname@tum.de. Sebastian Damrich is with the Hertie Institute for AI in Brain Health, University of T\"ubingen. email: sebastian.damrich@uni-tuebingen.de. Jacob Miller is the corresponding author.}

\teaser{
  \centering
  \includegraphics[width=0.9\linewidth]{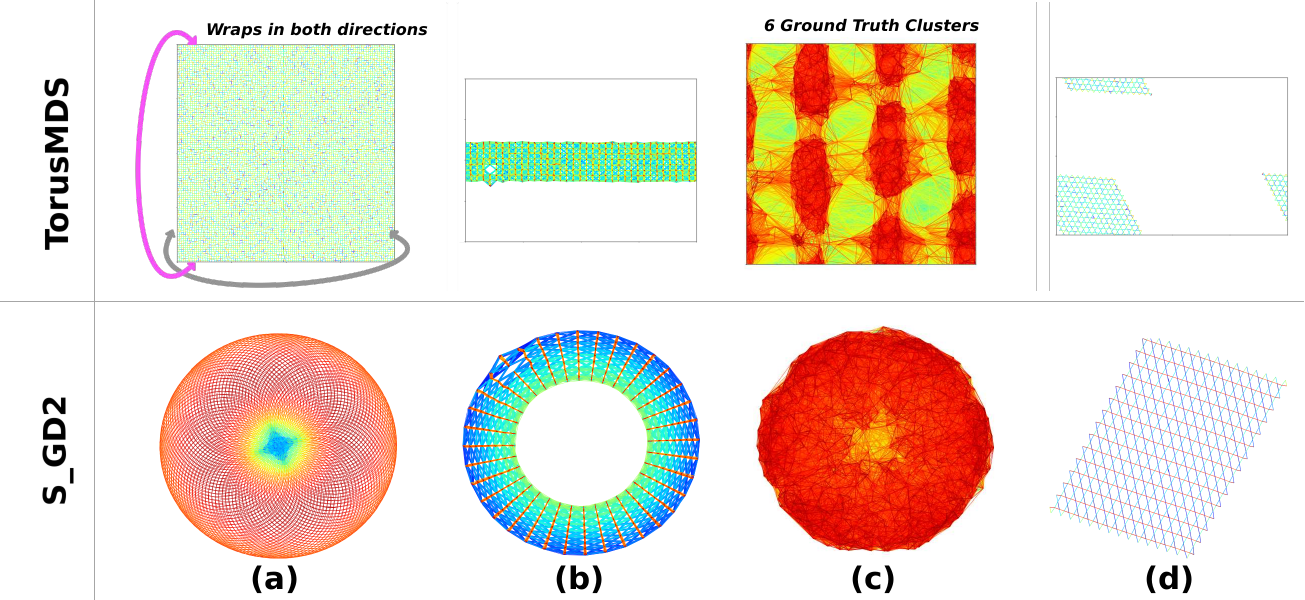}
  
  \caption{Drawings of (a) $G67$, (b) msc01440, (c) SBM\_k6\_n1007, and (d) dwg961a. Graphs (a, b, d) are from SuiteSparse; (c) is a stochastic block model. Top: Layouts produced by our algorithm \tmds, drawn in a rectangle with opposite sides identified. Bottom: layouts in the plane produced by \sgd~\cite{DBLP:journals/tvcg/ZhengPG19}. \tmds\ reveals periodic structure (a, b), highlights clusters (c), and accommodates nontoroidal graphs (d). Edge colors indicate compression (red), matched length (green), and stretching (blue). 
  More green edges indicate better preservation of edge lengths, consistent with the lower overall stress reported for these layouts.}
  \label{fig:teaser}
}

\abstract{
Graph and network embedding algorithms generally assume 2D as the drawing space, but other surfaces such as the torus are less well explored. Prior work has indicated that tasks such as cluster identification may benefit from being drawn on the surface of a flat torus, depicted as a wrapped visualization. In this work, we present a framework for multidimensional scaling of graph data to the flat torus. We utilize an efficient closed-form distance computation, parameterize the torus size and shear, and optimize both the layout and torus geometry with a stochastic gradient descent update scheme.
Experiments on real and synthetic data demonstrate improvements over prior approaches in quality for graphs with toroidal structure, and a case study demonstrates utility on real-world data. 
} %


\begin{document}

\firstsection{Introduction}

\maketitle

Graph and network data arise in nearly all domains, from infrastructure, biology and neuroscience to nearest-neighbor graphs of high-dimensional data. Understanding this type of data is a critical step in the exploratory data-analysis pipeline, allowing practitioners to develop an understanding of their data before committing to expensive analyses. Typically such data is visualized in two-dimensional Euclidean space, as this is the geometry of a sheet of paper or a computer monitor. However, this choice introduces distortions into the visualization that are often not carefully considered. For some data, other geometries may be a beneficial target space for visualization. Prior work has considered hyperbolic and spherical geometries
but the torus is less well studied.

A torus is a topological product of circles, best known as the surface of a doughnut. Since this familiar variant lies in 3D, is curved, and difficult to read, we instead embed graphs into the flat torus, a rectangle (or parallelogram) whose opposite sides are identified:
\rev{
The torus is an attractive embedding space for three reasons. First, its two independent loops can depict two independent periodic processes, and real data with such structure exist, including the grid-cell recordings in our case study~\cite{gardner2022toroidal}. Second, the torus has no boundary, so no vertices are pushed to a periphery, and pairs that would lie far apart in the plane can be placed close together by wrapping around; some graph distances can therefore be represented more faithfully. Third, user studies indicate that toroidal drawings improve the readability of cluster structure~\cite{DBLP:conf/chi/ChenDBM21,DBLP:conf/chi/ChenD0BM22}.
}

We study how to compute good toroidal layouts of graphs.
Prior approaches treat the size and shape of the torus as fixed at runtime, and do not always utilize the geodesic distance in optimization, which has implications for interpretability. Our formulation instead defines stress with respect to the geodesic distance on the flat torus. Further, our proposed TorusMDS model treats the torus size and shape as learnable parameters during layout, so they do not need to be fixed beforehand. Thus, we not only learn the node positions but the shape of the embedding space itself.
In summary, our contributions are:

\begin{compactitem}
\item \tmds, a toroidal embedding method that jointly optimizes the stress of the layout and the geometry of the torus.
\item A toroidal analog of Laplacian Eigenmaps, \spectral, which we use as a smart initialization strategy.
\item An experimental evaluation against state-of-the-art Euclidean~\cite{DBLP:journals/tvcg/ZhengPG19} and toroidal~\cite{DBLP:conf/chi/ChenDBM21} drawing algorithms on thousands of real-world and synthetic graphs, showing that our approach achieves lower stress for some graph classes.
\item A case study on a real dataset with inherent toroidal geometry, demonstrating the utility of \tmds.
\item A Python implementation with a scikit-learn interface.\footnote{\small{\url{https://github.com/JacobLMiller/torus-mds}}} 
\end{compactitem}

\section{Background and Related Work}
Graph drawing, which lays out the vertices of an abstract graph, and dimensionality reduction, which maps high-dimensional data points into a low-dimensional space, are two long-standing problems that share structural properties. In both, the goal is to assign each object a position so that relationships in the output space reflect the relationships among objects in the input (e.g., graph-theoretic or Euclidean distances). This shared formulation means that results in one setting are frequently applicable to the other, a connection recently made explicit by Paulovich et al.~\cite{paulovich2025dimensionality}.

The \textit{graph layout} problem is to assign coordinates to the vertices and routes to the edges of an abstract graph. Typically, edges are routed as straight-line segments between vertex endpoints, so positioning the vertices is sufficient. Many algorithms exist to produce layouts in the Euclidean plane for abstract graphs, including spectral decompositions~\cite{DBLP:conf/vissym/Koren04}, dimensionality reduction of graph-theoretic distances~\cite{gansner2004graph,kamada1989algorithm,DBLP:journals/cgf/KruigerRMKKT17}, and force-based simulations~\cite{DBLP:journals/spe/FruchtermanR91,DBLP:journals/jgaa/Noack07}.

\subsection{Background: Multidimensional Scaling}
Multidimensional Scaling (MDS) has a rich history in both graph drawing and dimensionality reduction. The premise is straightforward: given distances between a set of objects, find two-dimensional positions that match the input distances as closely as possible. The problem was first studied for statistical analysis by Torgerson~\cite{torgerson1952multidimensional}, Shepard~\cite{shepard1962analysis}, and Kruskal~\cite{kruskal1964multidimensional}, before being adapted into modern metric MDS by Sammon~\cite{sammon1969nonlinear}. 

Kamada and Kawai~\cite{kamada1989algorithm} first applied the MDS idea directly to graph drawing, proposing that a high-quality layout should have geometric distances between vertices proportional to their graph-theoretic distances. This %
algorithm or a variant thereof is included in most graph-drawing software packages, including NetworkX and Graphviz. The function optimized by MDS, known as stress, is also used to measure the quality of algorithms that do not optimize it. Further, stress is associated with human preference~\cite{mooney2025stress,li2026beauty} and better shortest-path task performance~\cite{mooney2025stress}; as of 2024, it was the third most frequently measured quality metric for graph-drawing algorithms, behind runtime and edge crossings~\cite{di2024evaluating}.

MDS algorithms minimize some variant of the stress function, which in its simplest form is defined as: 
\begin{equation}
    \label{eq:basic-stress}
    \sigma (X) = \sum_{i<j} w_{i,j} \left( ||X_i - X_j|| - \delta_{ij}\right)^2,
\end{equation}
where $X_i$ denotes the position of object $i$, $\delta_{ij}$ is the input distance between objects $i$ and $j$, and $w_{ij}$ weights the importance of the pair; in graph drawing typically $w_{ij} = \delta_{ij}^{-2}$.

Advances in MDS optimization come from both dimensionality reduction and graph drawing. De Leeuw~\cite{de1988convergence} proposed the SMACOF algorithm, which ensures monotonic decrease of the loss function and convergence to a stationary point. SMACOF was adapted for graph drawing by Gansner et al.~\cite{gansner2004graph}. Later, Zheng et al.~\cite{DBLP:journals/tvcg/ZhengPG19} showed that stochastic gradient descent is both more effective and faster than SMACOF for MDS of graph data. 
Results by Lambert et al.~\cite{lambert2022squadmds} partially confirm, as they propose a stochastic mini-batch approach based on quartets to minimize a stress variant.

\subsection{Non-Euclidean Layouts and Projections}

Non-Euclidean geometries offer some advantage for graph layout. Hyperbolic geometry provides focus+context interaction and, for tree-like and hierarchical graphs, lower distance distortion~\cite{munzner1995visualizing,munzner1997h3,lamping1995}.
Spherical geometry has also been explored as a layout space~\cite{kobourov2005non,DBLP:conf/chi/ChenD0BM22}, %
with MDS-based methods embedding graphs onto the surface of a sphere to better preserve geodesic distances for certain graph structures such as 3D polytopes and meshes~\cite{miller2023spherical}. 
A survey of non-Euclidean graph layout methods notes that while these geometries offer advantages for specific graph types, the torus remains comparatively underexplored, with a particular lack of scalable algorithms~\cite{miller2024state}, which our work addresses.

\paragraph*{Dimensionality Reduction:} Non-Euclidean variants of MDS optimize stress with respect to geodesic rather than Euclidean distances, allowing embeddings onto curved target manifolds such as the sphere~\cite{cox1991sphere,elbaz2005texture} and the hyperbolic plane~\cite{DBLP:journals/corr/abs-1105-5332}. Similarly, UMAP~\cite{mcinnes2018umap} is formulated in a way that admits arbitrary output metrics, enabling embeddings to non-Euclidean manifolds, including toroidal manifolds. Hyperbolic extensions to UMAP are also studied by Klimovskaia et al.~\cite{klimovskaia2020poincare}. This flexibility of input makes manifold learning methods, such as MDS, a natural starting point for toroidal graph layout, since the graph-theoretic distances to be preserved can be directly compared with geodesic distances on the target manifold.
While these tools demonstrate that geodesic-stress and non-Euclidean output are feasible, we offer a fully realized implementation of toroidal MDS with learnable geometry.

\begin{figure}[t]
    \centering
    \includegraphics[width=0.95\linewidth]{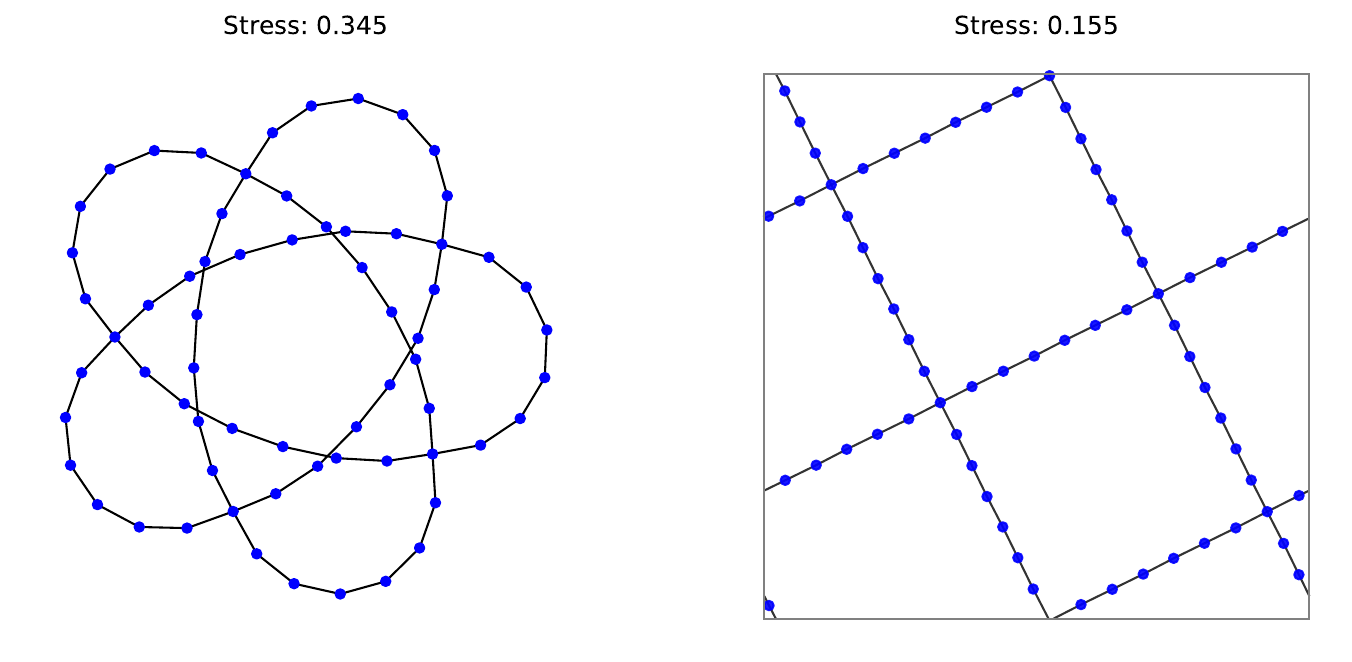}

    \parbox[c]{0.49\linewidth}{\centering (a)}
    \parbox[c]{0.49\linewidth}{\centering (b)}
    \caption{\rev{A subdivided $K_5$, drawn by (a) Euclidean MDS and (b) \tmds. \tmds\ reveals the graph's periodic structure while achieving lower geodesic stress.}}
    \label{fig:small_example}
\end{figure}

\subsection{Toroidal Graph Drawing}
\rev{
Drawing graphs on the torus is well studied in topological graph theory. Since the torus has genus one, it admits crossing-free drawings of many graphs that cannot be drawn without crossings in the plane, such as $K_5$ or $K_{3,3}$; see Figure~\ref{fig:small_example}. Mohar~\cite{mohar1996straight} showed that toroidal maps admit straight-line representations on the flat torus, and algorithms can construct such drawings~\cite{DBLP:journals/arscom/KocayNS01}, including drawings on polynomial-size grids\cite{aleardi2018canonical,gonccalves2014toroidal}.
In crystallography, periodic nets are related to a drawing on the torus~\cite{delgado2005equilibrium}. Kang and Gu~\cite{kang2022toroidal} obtain toroidal coordinates from pairs of Laplacian
eigenvectors, a construction we extend with \spectral. Note that these works target crossing-free or other special drawings of graphs with a given toroidal structure and are theoretical in nature; they neither apply to general graphs nor provide implementations or empirical results, which is the setting of this work.
}

{
Graph drawing on the torus is studied in a series of works by Chen et al. The first, DoughNets~\cite{DBLP:conf/chi/ChenDMB20}, introduced a stress-based force-directed algorithm for laying out %
graphs on a flat torus with a pannable, wraparound viewport, and evaluated its readability on small graphs with a user study of link-following and feature-identification tasks. That study found toroidal drawings to be 
as readable as traditional unwrapped layouts for these tasks when interactive panning was available, establishing wrapped toroidal layout as a viable visualization technique.
Subsequent work~\cite{DBLP:conf/chi/ChenDBM21} introduced a more robust layout algorithm, evaluated it on 200 synthetic graphs, and reported improved cluster-identification accuracy in a user study. These gains did not consistently extend to task-completion time.
A further study~\cite{DBLP:conf/chi/ChenD0BM22} 
compared Euclidean, toroidal, and spherical drawings, reporting cluster-identification accuracy gains for both non-Euclidean geometries.
Chen~\cite{CHEN2022} situates these results within a systematic exploration of the design space for interactive wrappable visualizations, encompassing both toroidal and spherical graph visualizations. 

\rev{
This line of work was later extended by Watanabe and
Onoue~\cite{watanabe2024cell}, who select the torus size by a golden-section search. The search covers a fixed range of square cell sizes and computes a new layout for every candidate size. 
In contrast, \tmds\ learns the size of the torus continuously, without a fixed range, supports rectangular and parallelogram tori in addition to square ones, and requires only a single layout run.
}

It is worth noting that the layout algorithms underlying the above drawing approaches do not optimize stress with respect to the toroidal geodesic. For each pair of nodes, its objective minimizes the squared error over the nine possible images in a $3\times 3$ tiling, selecting the image whose Euclidean distance is closest to the ideal distance $L\cdot D_{uv}$ (Eq.~1 of~\cite{DBLP:conf/chi/ChenDBM21}). The selected distance can exceed the geodesic distance and is thus not necessarily the geodesic distance; e.g., in Figure~\ref{fig:lines_square_torus}, the described selection rule may not choose the orange distance, but the purple, brown, or any of the other 8 if its length happens to be closer to the ideal distance. 
The choice of a non-geodesic objective has consequences for both optimization and the interpretation of the resulting stress. A reader does not know which of the nine different distances they should trust.
Stress with respect to the true toroidal geodesic might be high, even worse than in a Euclidean space, even though the data is indeed toroidal.  We now introduce a formulation that directly optimizes geodesic stress.

}

\section{TorusMDS}
\label{sec:torusmds}

Our MDS formulation uses the flat torus as its embedding space. It can be represented by a parallelogram whose opposite sides are identified: leaving through one side brings us back through the opposite side at the corresponding position.
Formally, the flat torus is the quotient $T=\R^2 / \Lambda$, where $\Lambda = \Z b_0 \oplus \Z b_1$ is a lattice generated by two non-collinear basis vectors $b_0, b_1\in \R^2$. Points $p,q \in \R^2$ represent the same point in $T$ if they differ by a lattice vector $\lambda = n_0 b_0 + n_1 b_1$, with $n_0,n_1\in\Z$. Thus, translating a point by an integer number of either basis vector does not change its position on the torus. The basis vectors span a fundamental parallelogram. Translating it by lattice vectors tiles the plane, with each tile containing an equivalent copy of every torus point. Choosing orthogonal unit-length vectors gives the square in Figure~\ref{fig:lines_square_torus}.

\subsection{Efficient Distance Computation}
\label{sec:distance-computation}
\begin{figure}
    \centering
    \includegraphics[width=0.9\linewidth]{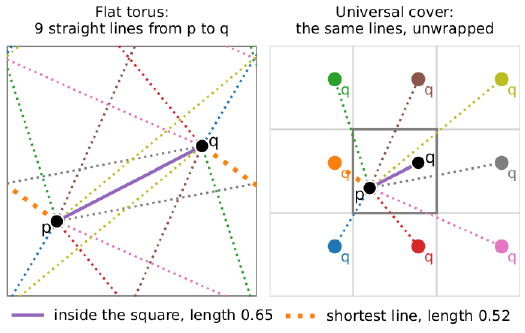}
    \caption{Candidate paths between two points $p$ and $q$ on a square flat torus. Left: A single fundamental square. Right: Part of the universal cover. Paths wrapping at most once horizontally and vertically are shown. The shortest path (dotted, orange) wraps around the boundary, unlike the direct path (solid, violet).}
    \label{fig:lines_square_torus}
\end{figure}

To compute the distance between two points on a torus is to find the shortest of the many ways to wrap around. Here, we demonstrate how this can be done efficiently without checking all 9 candidate paths.
Flat tori inherit their geometry from Euclidean space $\R^2$, so that geodesics are straight lines up to wrapping around boundaries. Unlike in Euclidean space, however, there are many such straight paths between two points $p$ and $q$ (Figure~\ref{fig:lines_square_torus}).
In the universal cover (the tiling of the plane by the parallelogram), these paths correspond to straight line segments connecting a fixed representative of $p$ to the infinitely many lattice-equivalent representatives of $q$. 
The shortest of these paths determines the distance between $p$ and $q$.
To find the correct shortest distance among this infinite set efficiently, we separate rectangular and a non-rectangular tori.

\subsubsection{Shortest distances on rectangular tori}
A rectangular torus is the product of two circles, one per axis, so the two coordinates can be treated independently. On a single circle, the distance between two points is simply the shorter of the two arcs connecting them; the wrapping choice on one axis does not affect the other, and the squared distances along the two axes add.
Formally, on rectangular tori with side lengths $r_0$ and $r_1$, we parametrize a point $p$ with two coordinates $p_0, p_1 \in [0, 1)$. Naively, the distance between two points $p$ and $q$ is given by minimizing over all integer copies of $p$ and $q$. Fixing one copy of $p$, it suffices to minimize over copies $q+(n_0, n_1)^\top$ with $n_0, n_1 \in \mathbb{Z}$ of $q$:

\begin{equation*}
    d(p, q) = \min_{n_0, n_1\in\mathbb{Z}}  \left\| \begin{pmatrix}
        r_0 & 0 \\ 0 & r_1
    \end{pmatrix} (q+(n_0, n_1)^\top - p)\right\|,
\end{equation*}
where $\| \cdot \|$ is the Euclidean norm. However, as the axes are orthogonal, we can perform the minimization in each direction separately:
\begin{align*}
    d(p, q)^2 
    &= \min_{n_0, n_1\in\mathbb{Z}} \left( r_0^2(q_0 + n_0 - p_0)^2 + r_1^2 (q_1 + n_1 - p_1)^2\right) \\
    &= r_0^2\, (\min_{n_0 \in \mathbb{Z}} |q_0 + n_0 - p_0|)^2 +  r_1^2\, (\min_{n_1 \in \mathbb{Z}} |q_1 + n_1 - p_1|)^2.
\end{align*} %
In other words, on a rectangular torus, the optimal horizontal wrapping depends only on the first coordinate and similarly vertically. The minimum is attained with the $n_0$ for which $|q_0 + n_0 - p_0| \in [0, 0.5]$, and similarly for the other coordinate. 
We can compute the minimizer in closed form by the map 
\begin{equation*}
    f: \R \to [-0.5, 0.5) \qquad x\mapsto x -\lfloor x+0.5\rfloor.
\end{equation*}
Since the coordinates of $p$ and $q$ live in $[0, 1)$, we have $q_0-p_0\in(-1, 1)$. For  $|x| < 1$, we have $|f(x)| = \min(|x|, 1-|x|)\in [0, 0.5]$, highlighting the selection of the better wrapping direction. Using $f$ yields the closed-form expression for the distance %
\begin{equation*}
    d(p, q)^2 = r_0^2\,f(q_0-p_0)^2 + r_1^2\,f(q_1-p_1)^2.
\end{equation*}

This result also follows  from viewing the flat torus as the product of two circles~\cite[Ex. 2.23]{lee2018introduction}.

\subsubsection{Shortest distances on non-rectangular tori}
\begin{figure}[h]
    \centering
    \includegraphics[trim={0 1.4cm 0 1.2cm},clip, width=\linewidth]{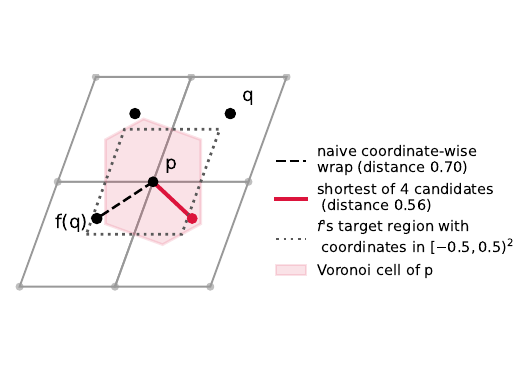}
    \caption{Coordinate-wise wrapping need not give the shortest distance on a non-rectangular torus. By translation, assume that $p$ is a lattice point. The representative selected by $f$ lies outside its Voronoi cell. For a Lagrange--Gauss-reduced basis, this cell lies within the four parallelograms incident to $p$, so checking four representatives of $q$ suffices.}
    \label{fig:para_dist}
\end{figure}

If the torus is not rectangular, the distance computation cannot be reduced to wrapping each axis individually~(Figure~\ref{fig:para_dist}).
Moreover, since the geometry of a flat torus $T$ is defined by its lattice $\Lambda$, different-looking fundamental parallelograms corresponding to different bases of $\Lambda$ can encode the same toroidal geometry. This complicates both distance computation and geometry learning. To address both issues, we consider only Lagrange--Gauss-reduced lattice bases, i.e., bases whose parallelograms are as rectangular as possible for a given lattice $\Lambda$~\cite[Sec.~17.1]{galbraith2012mathematics}. 

Every lattice admits a Lagrange--Gauss-reduced basis, which can be found with an efficient reduction algorithm similar to finding the greatest common divisor of two numbers. Hence, we do not overlook any toroidal geometry when restricting ourselves to Lagrange--Gauss-reduced bases.

Let $u_i = f(q_i- p_i), i=0,1$ be the representative of $q-p$ with coefficients in $[-0.5, 0.5)$. By the four-vertex property of Lagrange--Gauss-reduced bases \cite[Thm.~2.3]{jiang2009covering}, see also Appendix~\ref{sec:four-corners}, the shortest distance between $p$ and $q$ is given by 
\begin{equation*}
d(p, q) = 
    \min_{\substack{m\in\{0, \sign(u_0)\}}\\n\in\{0, \sign(u_1)\}}\bigg \|B\begin{pmatrix}
        u_0-m\\
        u_1-n
    \end{pmatrix}\bigg\|,
\end{equation*}
where $\sign(x)$ is the sign $\pm 1$ of the argument $x$ ($\sign(0)=0$) and $B=(b_0, b_1)$ the matrix whose columns are the basis vectors. So only four among the infinitely many candidates need to be checked.

\subsubsection{Concise distance expression}
Given a lattice basis $B = (b_0, b_1)$,  the toroidal distance computation depends on the metric (Gram matrix) $G = B^\top B$. 
A point is stored by its basis coordinates $p \in [0,1)^2$, with Euclidean position $Bp$. The length of a displacement \rev{$\delta\in\mathbb{R}^2$ in basis coordinates is $\sqrt{\delta^\top G\delta}$}; the geometry enters this expression only through $G$, which is diagonal for rectangular tori and has off-diagonal entry $\langle b_0,b_1\rangle$, encoding shear.
Computing $d(p,q)$ then reduces to selecting the wrapping $\delta$ that yields the shortest length.%
In both rectangular and non-rectangular cases,
$d(p, q) = \sqrt{\delta^\top G \delta}$
and the geometry differs only in how 
$\delta$ is chosen and the elements of $G$. Expressing every geometry through the single metric $G$ thus yields one distance formula and one stress gradient across all parametrizations.

\subsection{Parameterizing the Torus}

We parametrize the torus by a global scale $\alpha$ and a basis of its lattice. The first basis vector is always chosen to be parallel to $(1,0)$. 

\paragraph*{Rectangular:}
A square torus has equal side lengths. It is described by the basis vectors $b_0 = (\alpha,0), b_1 = (0,\alpha)$. 
A rectangular torus maintains orthogonal basis vectors, but can have differing side lengths. 
Representing each side length explicitly caused optimization difficulties. Instead, we parameterize a rectangular torus by the side length of one basis vector and the aspect ratio.
Given aspect ratio $a$, the basis is as $b_0 = (\alpha,0), b_1 = (0,\tfrac{\alpha}{a})$, so that $a = \tfrac{||b_0||}{||b_1||}$. We represent $\log(a)$ internally, 
so that any real value yields a positive aspect ratio, and is symmetric i.e. a rectangle and its transpose correspond to $\pm \log a$.

\paragraph*{Parallelogram:}
Again the first basis vector is $b_0=(\alpha, 0)$. We parametrize the second basis vector as $b_1=\alpha(x, y)$. A basis is Lagrange--Gauss-reduced if and only if $|x|\leq 0.5$ and $x^2 + y^2 \geq 1$. We also require $y > 0$ to avoid degenerate lattices.

\subsection{Toroidal Laplacian Eigenmaps}
\rev{
To obtain a computationally cheap smart initialization technique, we adapt the construction of Kang and Gu~\cite{kang2022toroidal} to a Toroidal Laplacian Eigenmaps (\spectral). We replace their symmetry-based selection with geometric criteria, and handle the aspect ratio of the torus as well as higher harmonics.}
\rev{Like PivotMDS~\cite{DBLP:conf/gd/BrandesP06} and spectral graph drawing~\cite{DBLP:conf/vissym/Koren04}, \spectral\ computes coordinates through an eigenvector-based approach.}

The intuition is that the eigenvectors of the Laplacian of a graph with low eigenvalues approximate the smoothest functions on the underlying manifold. On a torus, these are waves wrapping around each of its two loops; the phase of each wave at a vertex gives its position along that loop yielding toroidal coordinates.

The real eigenfunctions of the Laplace--Beltrami operator on the rectangular torus with lattice basis $(r_0, 0), (0, r_1)$ are the real and imaginary parts of
\begin{align*}
    \phi_{n_0, n_1}(x_0, x_1) = e^{2\pi i\left(\frac{n_0x_0}{r_0} +\frac{n_1x_1}{r_1}\right)}
\end{align*}
with eigenvalues
$\lambda_{n_0, n_1} =  4\pi^2 \left(\frac{n_0^2}{r_0^2} + \frac{n_1^2}{r_1^2}\right)$ ~\cite[II.2]{chavel1984eigenvalues}.
All but the zero eigenvalue have multiplicity two.
Thus, if we have access to approximations of the eigenvector/eigenvalue pairs corresponding to $(n_0, n_1) = (1, 0)$ and $(n_0, n_1)=(0,1)$ on finite data, we obtain a spectral initialization whose $i$-th point $p^i$ is given by
\begin{equation*}
    p^i = \big(\sphericalangle \phi_{1, 0}(i), \sphericalangle \phi_{0,1}(i)\big)/ 2\pi \in [0, 1),
\end{equation*}
where $\sphericalangle$ turns a complex number of modulus one to the corresponding angle in radians. We also get an initialization for the aspect ratio by 
$a = \sqrt{\frac{\lambda_{1,0}}{\lambda_{0,1}}}$.
We initialize the absolute scale of the torus so that its diameter matches the diameter of the graph (both scaled to one). Thus, we set side-lengths such that the diameter is $1$: 
$$
r_0 = \frac{2a}{\sqrt{a^2+1}} \quad\text{ and } \quad r_1 = \frac{2}{\sqrt{a^2+1}}.
$$

We first compute the all-pairs shortest-path distance matrix $D$ and construct a $k$-nearest-neighbor graph from it (using $k=15$ by default). We then estimate the eigenfunctions and eigenvalues by spectral decomposition of its symmetrically normalized graph Laplacian.
After discarding the first eigenvector, whose eigenvalue is zero, we associate the first pair of eigenvectors and eigenvalues with $n_0=1, n_1=0$ and the second one with $n_0=0, n_1=1$, assuming that these are the ones with the lowest eigenvalues.

There are two caveats to this approach. First, in case of a near square toroidal graph, the first two pairs of eigenvectors might be mixed because their eigenvalues are similar. Second, for true aspect ratios above $2$ or below $0.5$ harmonics $\phi_{n_0, 0}$ with $n_0 > 1$ might have lower eigenvalue than eigenvector $\phi_{0, n_1}$, e.g., $\lambda_{2, 0} < \lambda_{0, 1}$. Therefore, we run heuristic checks to disentangle mixed eigenspaces and to discard harmonics (Appendix~\ref{app:details_spectral_init}).

\subsection{Optimization}

\paragraph*{Initialization:}
We initialize either with \spectral\ or by sampling each vertex independently and uniformly from the centered square $[0.25,0.75]^2\subset[0,1)^2$. Restricting random positions to this square helped \tmds\ find Euclidean layouts on Euclidean graphs without hindering the recovery of toroidal structure.

\paragraph*{Gauss-reduction:}
When learning non-rectangular toroidal geometries, we might update the parameters so that the learned lattice basis is no longer Lagrange--Gauss-reduced. Therefore, we check if the current basis is Lagrange--Gauss-reduced after each batch. If not, we perform the Gauss-reduction and update the parametrization of all points to their equivalent layout on the reduced basis (Appendix~\ref{sec:lg-reduction}). This leads to a worst-case runtime of $O(n)$ per batch. 

\begin{figure*}[ht]
    \centering
    
    \includegraphics[trim={0 0.5cm 0 0},clip, width=\linewidth]{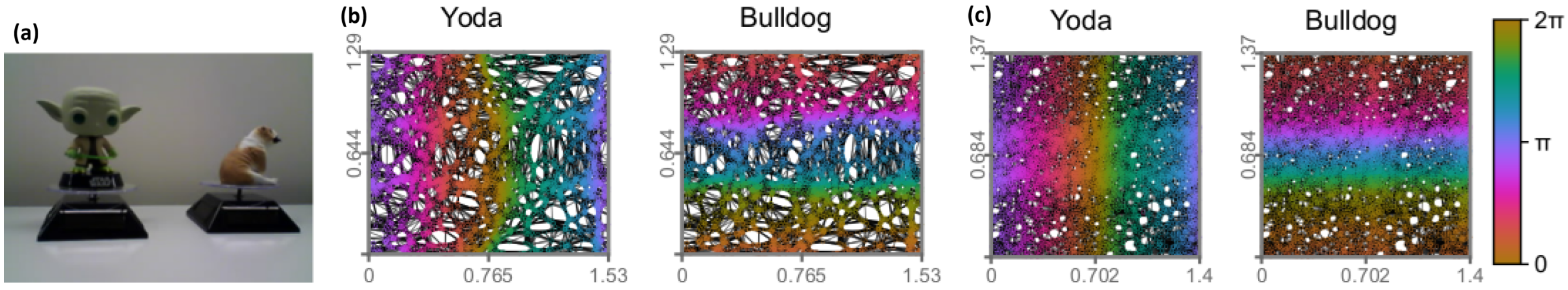}
    \caption{Yoda Bulldog dataset. (a) Sample image. (b) \spectral\ layout. (c) \smarttmds\ layout. Each layout is shown twice, colored by the rotation angle of Yoda (left) and the bulldog (right), revealing the two periodic directions. Optimizing the spectral layout with \tmds\ reduces stress from approximately $0.134$ to $0.040$, while retaining both periodic directions.}
    \label{fig:YB}
\end{figure*}

\begin{figure}[ht]
    \centering
    \includegraphics[width=0.26\linewidth]{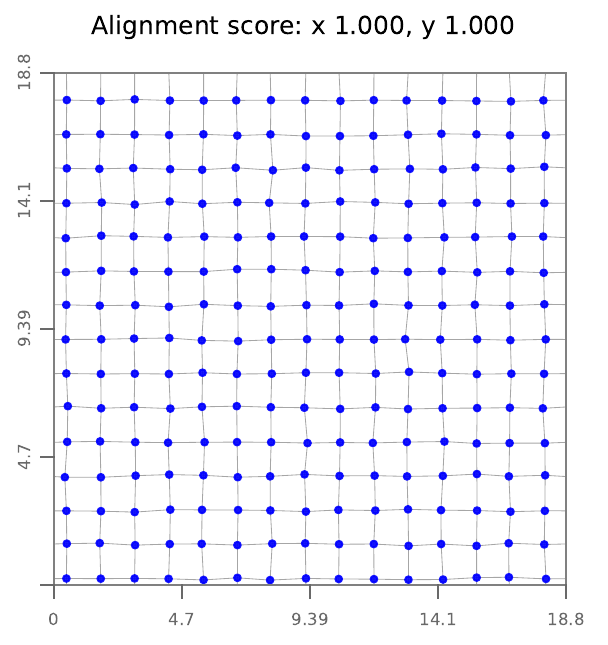}
    \includegraphics[width=0.33\linewidth]{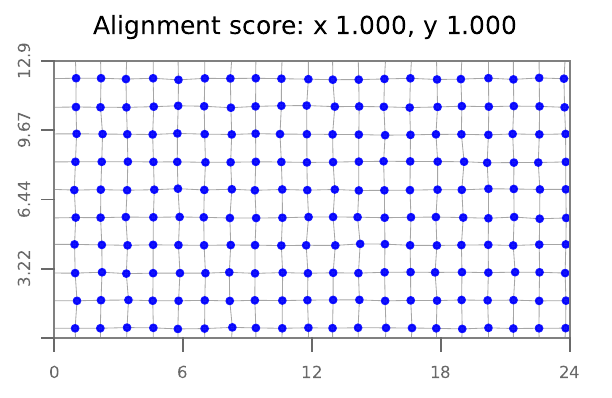}
    \includegraphics[width=0.39\linewidth]{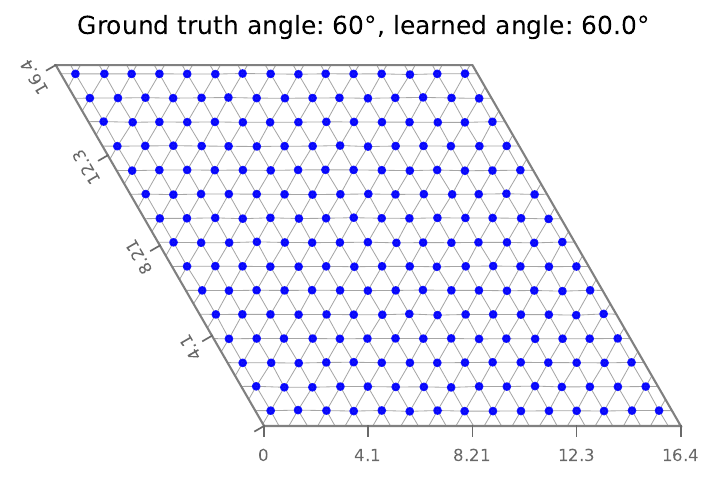}

    \parbox[c]{0.32\linewidth}{\centering (a)}
    \parbox[c]{0.32\linewidth}{\centering (b)}    
    \parbox[c]{0.32\linewidth}{\centering (c)}        
    \caption{Drawings of (a) square, (b) rectangular, and (c) triangular toroidal lattice graphs. \tmds\ automatically learns a torus geometry suited to each lattice structure.}
    \label{fig:grid}
\end{figure}

\paragraph*{Update rule:}
Following prior Euclidean~\cite{DBLP:journals/tvcg/ZhengPG19,hangan2026} and toroidal~\cite{DBLP:conf/chi/ChenD0BM22} approaches, we optimize vertex coordinates by stochastic gradient descent (SGD) on sampled vertex pairs.
SGD approximates the full gradient using a subset of loss terms. For stress, each term measures the weighted squared discrepancy between the ideal and realized distance of a vertex pair.

For a sampled pair $(i,j)$ with coordinates $p_i, p_j \in [0,1)^2$, let $\delta = (dp_0, dp_1)^\top$ be the shortest representative of the displacement $p_j - p_i$, selected as described in Section~\ref{sec:distance-computation}, and let $r_{ij} = \sqrt{\delta^\top G\, \delta}$
\rev{
denote the actual geodesic distance. The global scale $\alpha$ is already included in $B$ and therefore in $G$.
During each position update, the geometry parameters are held fixed.}
The gradient of the pair's stress contribution is then
\begin{equation}
    \nabla_{p_i} = -2\, w_{ij}\,(r_{ij} - d_{ij})\,\frac{G\, \delta}{r_{ij}},
\end{equation}
where 
$d_{ij}$ the graph-theoretic distance, and $w_{ij}$ the pair weight. The gradient is applied 
to $p_i$ and $p_j$, after which both are wrapped back into $[0,1)^2$.

\paragraph*{Learning rate schedule:}
The per-pair position step size follows an exponential-plus-harmonic-decay schedule,
\begin{equation}
    \eta_t = \max\left(\eta_0\, e^{-t/\tau} + \frac{\eta}{1 + \eta t},\; 10^{-4}\right),
\end{equation}
where $t$ is the global iteration index, $\eta$ is the base learning rate (the tail's initial step size, decaying thereafter, equivalent to $1/(c+t)$ with $c=1/\eta$), $\eta_0$ is the starting strength, and $\tau$ controls the decay speed (default $\tau = 25$). This term decays after a few multiples of $\tau$, leaving only the harmonic decay; this is similar to the two-phase schedule proposed in Zheng et al.~\cite{DBLP:journals/tvcg/ZhengPG19}. 
\rev{We omit the overshoot threshold of \sgd\ early in the schedule: on the torus a large step wraps a vertex around rather than diverging, which helps it escape poor configurations.} 
Random starts use $\eta_0 = 10$, $\eta = 1$ to escape poor configurations; informed layouts use $\eta_0 = 0$, $\eta = 0.1$ to preserve the initialization. Geometry parameters learned by gradient steps use a separate constant rate $\eta_g = 0.01$, \rev{since a decaying rate freezes the geometry before the positions settle.}

\paragraph*{Sampling strategy:}
At each step, a batch of vertex pairs is sampled from all unordered vertex pairs.
By default, pairs are sampled without replacement within a batch and re-sampled fresh for every batch; batches are grouped into epochs of 128 samples. 

\paragraph*{Geometry parameters:}
In addition to vertex coordinates, the optimizer can jointly learn the torus's shape: its side lengths, and, for non-rectangular tori, a shear $x$ and height parameter $y$. Different learning modes are supported, so the parameterization is only as complex as desired. The scale $\alpha$ is by default updated via an exact per-batch closed-form update (minimizing stress over $\alpha$ alone, holding everything else fixed).
The remaining shape parameters are updated by gradient steps at the constant geometry learning rate $\eta_g$. 
For the parallelogram mode, the shear and height are encoded in the second basis vector 
, and the underlying lattice basis is 
kept reduced throughout optimization. 
The torus angle $\theta$ is thus restricted to $[60^\circ, 120^\circ]$.

\begin{table*}[h!]
\setlength{\tabcolsep}{0pt}
\centering
\renewcommand{\arraystretch}{0.}
\caption{Example drawings produced by each algorithm on SBM, toroidal GRG, and SuiteSparse instances. Opposite sides are identified in toroidal drawings. Edge colors indicate compression (red), matched length (green), and stretching (blue).}
\label{tab:drawings}
\begin{tabular}{lc|ccccc}
\toprule
 & \sgd & \chen & \spectral & \smarttmds & \randtmds & \paralleltmds \\
\midrule
\parbox{2cm}{SBM\\ 6 blocks\\ $|V|=2564$} & \parbox{2.2cm}{\centering \includegraphics[width=2.2cm]{figures/drawings/SBM_k6_n2564_s_gd2.png}} & \parbox{2.2cm}{\centering \includegraphics[width=2.2cm]{figures/drawings/SBM_k6_n2564_wrap_python.png}} & \parbox{2.2cm}{\centering \includegraphics[width=2.2cm]{figures/drawings/SBM_k6_n2564_TorusMDS_spectral_init.png}} & \parbox{2.2cm}{\centering \includegraphics[width=2.2cm]{figures/drawings/SBM_k6_n2564_TorusMDS_smart_1x_scale2.png}} & \parbox{2.2cm}{\centering \includegraphics[width=2.2cm]{figures/drawings/SBM_k6_n2564_TorusMDS_random_1x_scale2.png}} & \parbox{2.2cm}{\centering \includegraphics[width=2.2cm]{figures/drawings/SBM_k6_n2564_TorusMDS_parallelogram.png}} \\
\parbox{2cm}{Toroidal GRG\\$|V|=1179$} & \parbox{2.2cm}{\centering \includegraphics[width=2.2cm]{figures/drawings/tgrg_n1179_s_gd2.png}} & \parbox{2.2cm}{\centering \includegraphics[width=2.2cm]{figures/drawings/tgrg_n1179_wrap_python.png}} & \parbox{2.2cm}{\centering \includegraphics[width=2.2cm]{figures/drawings/tgrg_n1179_TorusMDS_spectral_init.png}} & \parbox{2.2cm}{\centering \includegraphics[width=2.2cm]{figures/drawings/tgrg_n1179_TorusMDS_smart_1x_scale2.png}} & \parbox{2.2cm}{\centering \includegraphics[width=2.2cm]{figures/drawings/tgrg_n1179_TorusMDS_random_1x_scale2.png}} & \parbox{2.2cm}{\centering \includegraphics[width=2.2cm]{figures/drawings/tgrg_n1179_TorusMDS_parallelogram.png}} \\
\parbox{2cm}{SuiteSparse\\can\_229\\$|V|=229$} & \parbox{2.2cm}{\centering \includegraphics[width=2.2cm]{figures/drawings/exp_366_s_gd2.png}} & \parbox{2.2cm}{\centering \includegraphics[width=2.2cm]{figures/drawings/exp_366_wrap_python.png}} & \parbox{2.2cm}{\centering \includegraphics[width=2.2cm]{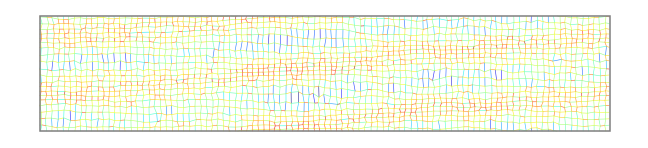}} & \parbox{2.2cm}{\centering \includegraphics[width=2.2cm]{figures/drawings/exp_366_TorusMDS_smart_1x_scale2.png}} & \parbox{2.2cm}{\centering \includegraphics[width=2.2cm]{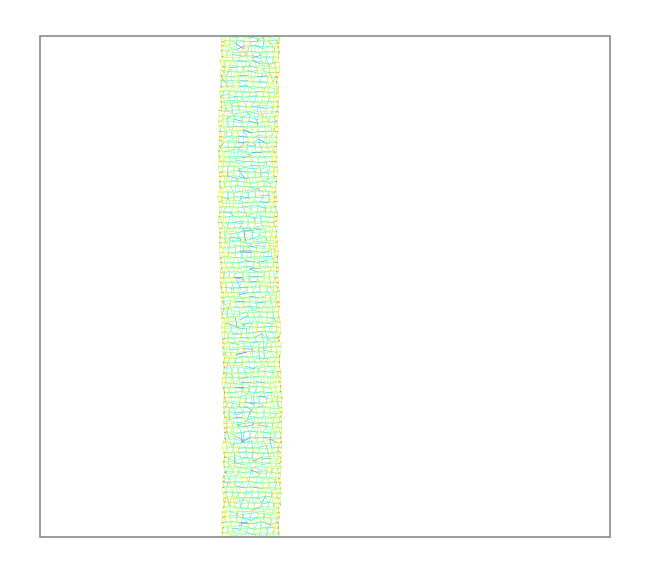}} & \parbox{2.2cm}{\centering \includegraphics[width=2.2cm]{figures/drawings/exp_366_TorusMDS_parallelogram.png}} \\
\bottomrule
\end{tabular}
\end{table*}

\paragraph*{Convergence:}
Optimization runs for a fixed maximum number of iterations by default (10,000), but checks for convergence by a relative-improvement estimation: every few iterations, stress is evaluated on a subsample of pairs, and if the relative change in this sampled stress falls below a tolerance for a set number of consecutive trials (default 5), optimization halts. 

\section{Synthetic Structures}
\tmds\ uses several optimization choices and shape parameters, including the scale $\alpha$, aspect ratio, $a$, and parallelogram parameters, $x$ and $y$, that may interact in nontrivial ways. Before evaluating it quantitatively, we demonstrate its behavior on graphs with known ground-truth toroidal structure, starting with the simplest setting and adding parameters to model more complex structures.

\rev{\paragraph{Alignment Measure:}
To measure alignment with a ground-truth periodic factor $f$ (e.g., the
row or column of a lattice), let $\theta_f \in [0, 2\pi)^n$ be the
ground-truth angle of each of the $n$ vertices, and let
$p_k \in [0, 1)^n$ be their fractional coordinates along torus direction
$k \in \{0, 1\}$. We use the alignment score
\begin{align*}
s_{f,k} = \frac{\max\left(|z_f^\top z'_k|, |z_f^\top \overline{z'_k}|\right)}{n},\quad
z_f = \exp(i\theta_f),\quad z'_k = \exp(2\pi i p_k),
\end{align*}
with elementwise exponentials. The
maximum makes the score independent of orientation, and the absolute value
makes it invariant to translation. The score lies in $[0, 1]$ and equals
$1$ exactly when $2\pi p_k$ matches $\theta_f$ up to translation and
reflection.}

\paragraph{Periodic Grid Graphs:} We first restrict ourselves to the square setting, where only the global torus size $\alpha$ and the vertex coordinates are updated. Figure~\ref{fig:grid} (a) shows a $15 \times 15$ periodic square lattice. Starting from a random initialization and torus size of $1.0$, the algorithm increases the torus size and produces an equally spaced square grid that wraps horizontally and vertically. \rev{The alignment score in both the horizontal and vertical directions is near perfect, rounding to $1.0$ for both.}

Next, we allow the algorithm to update both the size $\alpha$ and the aspect ratio $a$ of the torus. Figure~\ref{fig:grid} (b) shows a $10\times 20$ periodic lattice, for which \tmds\ learns a geometry roughly twice as tall as it is wide. Further examples show that square grids yield near-square tori and rectangular grids of varying dimensions yield tori near the corresponding aspect ratio. \rev{Just as in the square case, the alignment score in both horizontal and vertical directions is near perfect, rounding to $1.0$ for both directions. }

Finally, we allow the basis vectors of the fundamental polygon to change during optimization, resulting in a parallelogram. A periodic triangular lattice can be represented naturally on a rhombic torus whose smaller internal angle is $60^\circ$. As shown in Figure~\ref{fig:grid}(c), the parallelogram mode of \tmds\ finds a layout with nearly equal side lengths, i.e., a rhombus. Its learned angle is also nearly exactly $60^\circ$.

\paragraph{Image Dataset:} We now use a real dataset with a known toroidal structure. The YodaBulldog dataset~\cite{lederman2018learning}
contains $n=8100$ images of two figurines (a Yoda and a bulldog), photographed from a fixed viewpoint while each rotates at a different frequency; see Figure~\ref{fig:YB} (a). 
Because these rotations are independent, this creates two distinct periods, so the data's natural structure is a product of two circles, i.e., a torus.

We obtained the data from the authors of Lederman et al.~\cite{lederman2018learning}. We preprocessed the images by flattening the spatial dimensions, reducing them to the first 50 principal components, and computing shortest paths on the symmetric $15$-nearest-neighbor graph of the data (normalized to a diameter of 1). This graph is then the input 
to \tmds\ in rectangular learning mode. 

\rev{
To evaluate whether the recovered layout captures the true structure, we extract a ground-truth rotation angle for each figurine: we split each image vertically so that each half contains a single figurine, project each image series onto eight random directions, identify the dominant frequency as the peak of the Fourier power spectrum, convert it to an angle, and average the aligned angles across the eight directions. 
This serves as the ground truth for the alignment score. 
}
\spectral\ produced an embedding~(Figure~\ref{fig:YB}b) with stress $\approx0.134$ and torus directions well aligned with the rotation angles ($s_{\text{Y},0}\approx 0.98$ and $s_{\text{B},1}\approx 0.96$). Further optimization with \tmds\ decreased stress to $0.040\pm 0.003$ but reduced the circular alignment  for the bulldog direction ($s_{\text{B},1}\approx 0.88$); alignment for the Yoda direction remained high ($s_{\text{Y},0}\approx 0.99$). Spectral initialization was important on this dataset: random initialization led to higher stress ($0.35 \pm  0.02$) and poorer circular alignment ($s_{\text{Y},0}= 0.53 \pm 0.15$ and $s_{\text{B},1}= 0.26\pm 0.03$).

Together, these results show that \tmds\ can recover toroidal structures when the ground-truth layout is known. We next evaluate its performance on a larger corpus of data containing both toroidal and nontoroidal structures.

\section{Evaluation}
We present a quantitative evaluation of \tmds, comparing against state-of-the-art Euclidean and toroidal layout algorithms.

\subsection{Experimental Setup}
All experiments were run on a Linux server (Rocky Linux 9.7, kernel 5.14) equipped with two AMD EPYC 9555 64-core processors (256 hardware threads total) and 2.2 TB of RAM.

\paragraph*{Datasets:}
Our evaluation includes three dataset groups.
First, we generate $1000$ \emph{stochastic block model} (SBM) graphs~\cite{holland1983stochastic} with between $100$ and $10,000$ vertices, each with between $3$ and $8$ blocks, and edge probabilities $p_{\mathrm{in}} = 0.8$ and $p_{\mathrm{out}} = 0.3$. Prior work indicates that such strongly clustered graphs can be represented effectively on the torus~\cite{DBLP:conf/chi/ChenDBM21}.

Second, we generate $1000$ \emph{geometric random graphs} (GRG) by sampling points uniformly within a domain and connecting pairs closer than a threshold $\epsilon$. We consider both Euclidean and toroidal domains: Euclidean points are sampled from the unit square, and toroidal points from the unit fundamental square with wraparound. In both cases, $\epsilon$ is drawn uniformly from $[0.05, 0.2]$, with the number of vertices between $100$ and $10,000$. 
We include these to test whether \tmds\ can recover noisier toroidal geometry and to understand how it performs on truly Euclidean graphs.

Finally, we include all matrices (interpreted as graphs) with up to $10,000$ vertices from the SuiteSparse matrix collection~\cite{DBLP:journals/toms/DavisH11}, totaling $1039$ instances. Many of these lack a toroidal structure; however, we include them to show the external validity of \tmds.

\paragraph*{Algorithms:}
We compare \rev{six} algorithms: \sgd~\cite{DBLP:journals/tvcg/ZhengPG19}, a state-of-the-art Euclidean MDS algorithm for graph drawing, as a Euclidean baseline; the \chen\ toroidal algorithm of Chen et al.~\cite{DBLP:conf/chi/ChenDBM21}; the proposed \spectral\ fast toroidal embedding; and \rev{three} variants of \tmds\ (as described in Section~\ref{sec:torusmds}). \randtmds\ starts from a random initialization, whereas \smarttmds\ starts from \spectral\ as the initialization.
We also include \partmds, which starts from a random initialization in parallelogram mode.
We note that stress gains in this mode may come from only a change in the geometry and not a meaningful change in the layout; we include the comparison for completeness.

The reference implementation of \chen\ is publicly available in TypeScript~\footnote{\small{\url{https://github.com/Kun-Ting/its-a-wrap/} -- accessed Nov 2026}}.
For a fair comparison, we reimplemented it in Python and used the parameters from the authors' live-demo~\footnote{\small{\url{https://observablehq.com/@kun-ting/its-a-wrap} -- accessed Nov 2026}}.
The Python version closely matches the original stress results and is, on average, roughly $11.5\times$ faster at about half the peak memory (see Section~\ref{sec:fast-distance-comparison}). We use it for the main comparison.

\begin{figure*}[ht]
    \centering
    \includegraphics[width=0.24\linewidth]{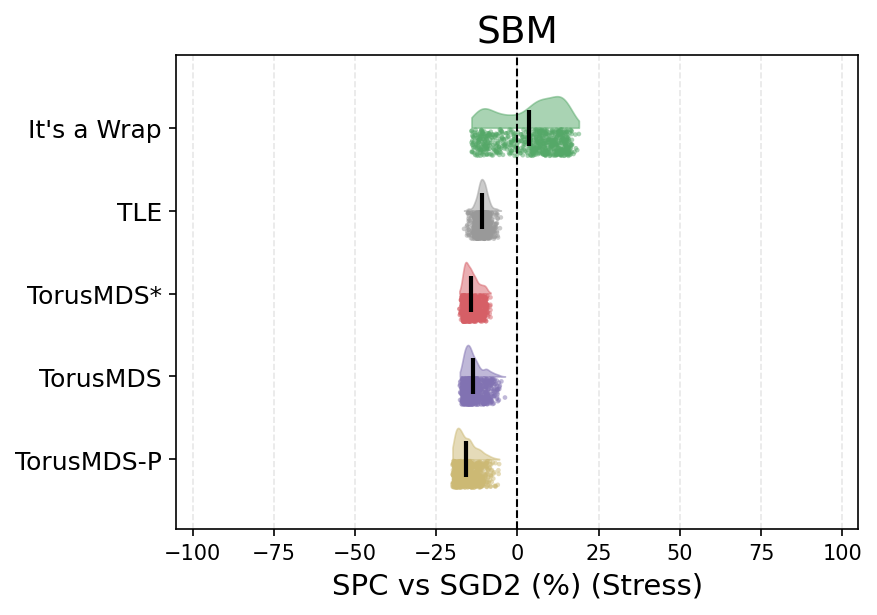}
    \includegraphics[width=0.24\linewidth]{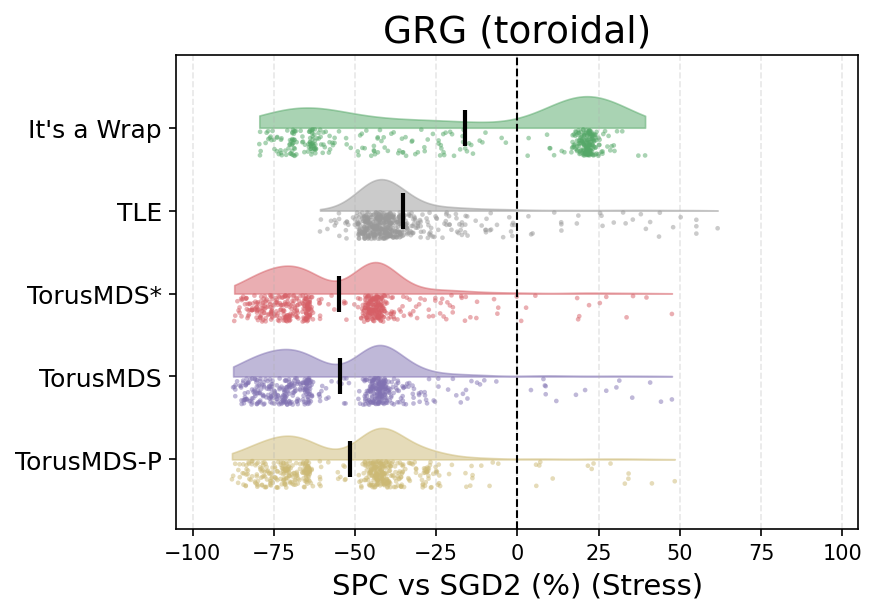}    
    \includegraphics[width=0.24\linewidth]{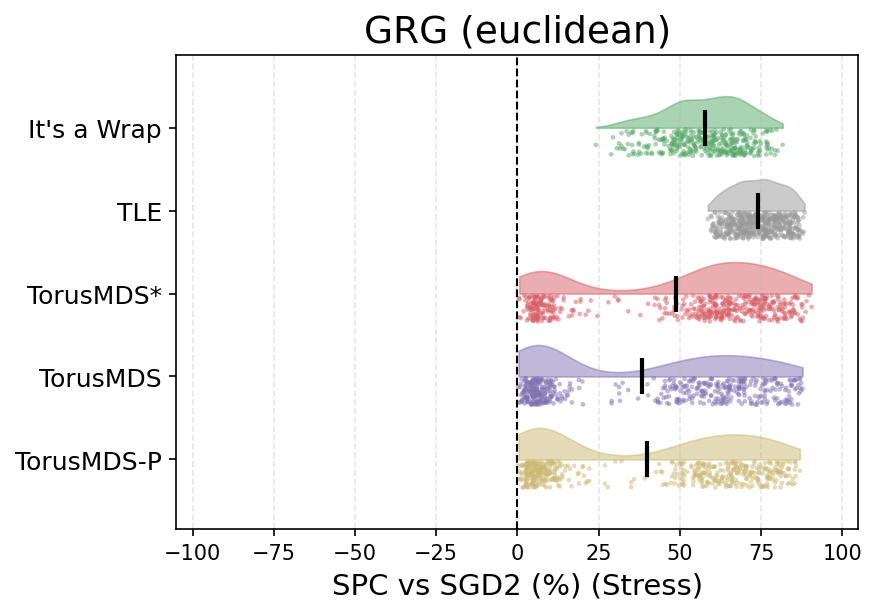}
    \includegraphics[width=0.24\linewidth]{figures/SPC/combined_spc_raincloud_stress_suitesparse.png}

    \includegraphics[width=0.24\linewidth]{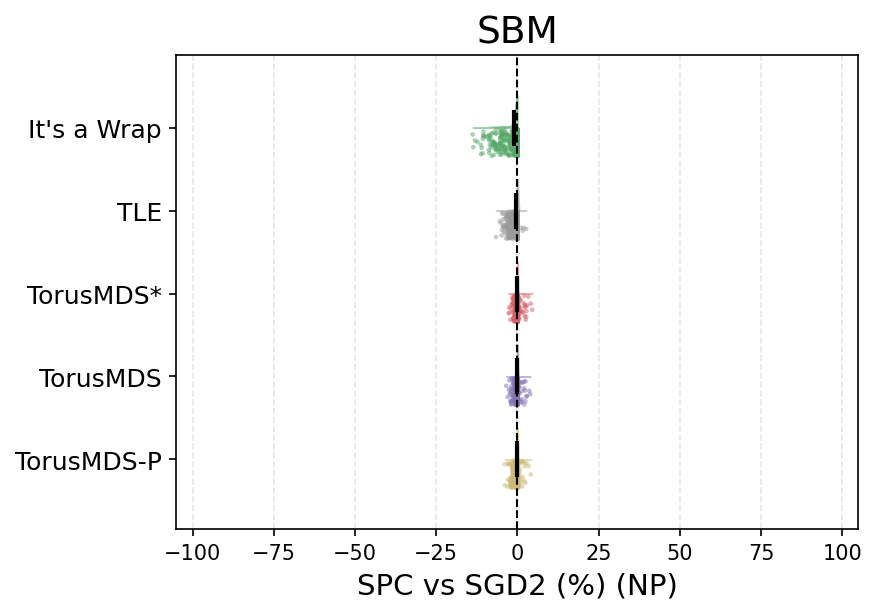}
    \includegraphics[width=0.24\linewidth]{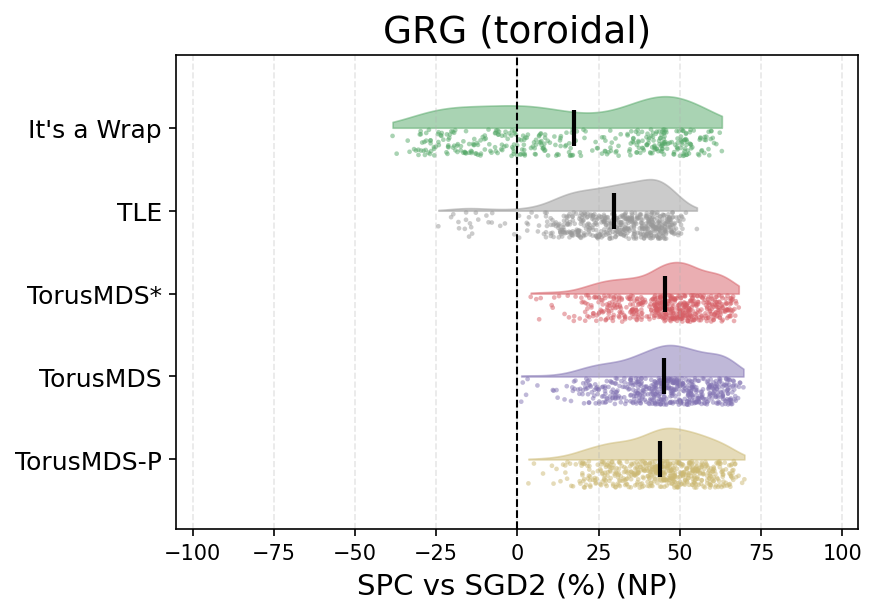}    
    \includegraphics[width=0.24\linewidth]{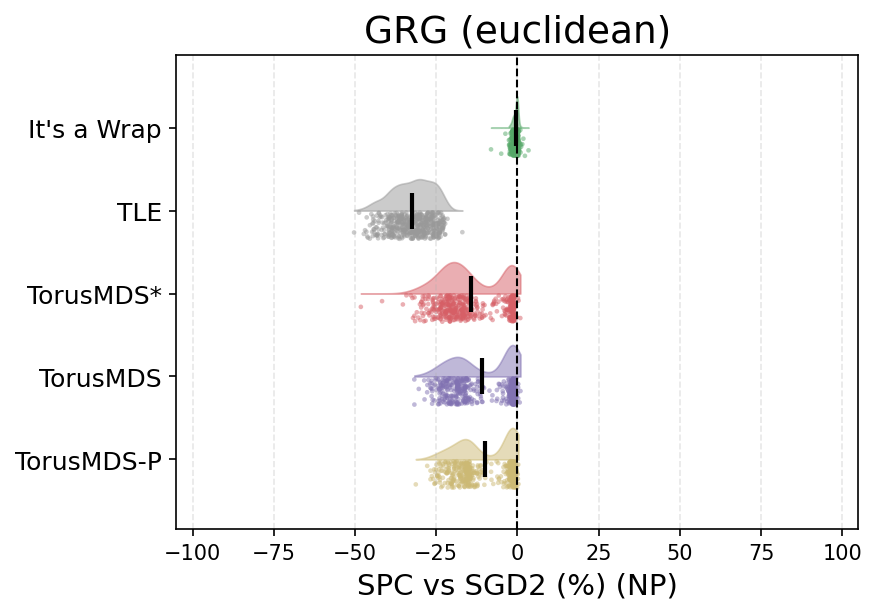}
    \includegraphics[width=0.24\linewidth]{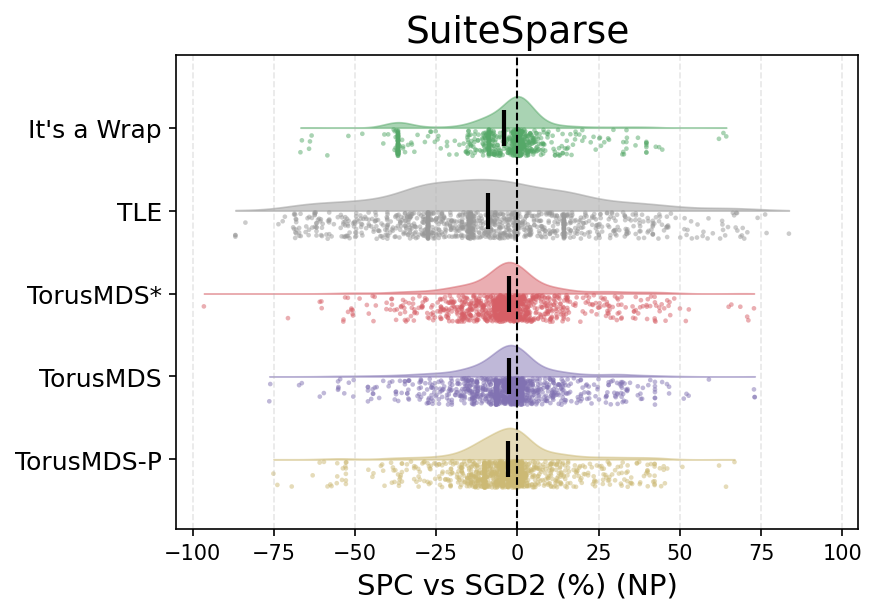}    
    \caption{Per-instance SPC relative to \sgd\ in geodesic normalized stress (top) and neighborhood preservation (bottom). Negative values are better for stress; positive values are better for neighborhood preservation.}
    \label{fig:spc-dist}
\end{figure*}

\begin{figure*}
    \centering
    \includegraphics[width=0.32\linewidth]{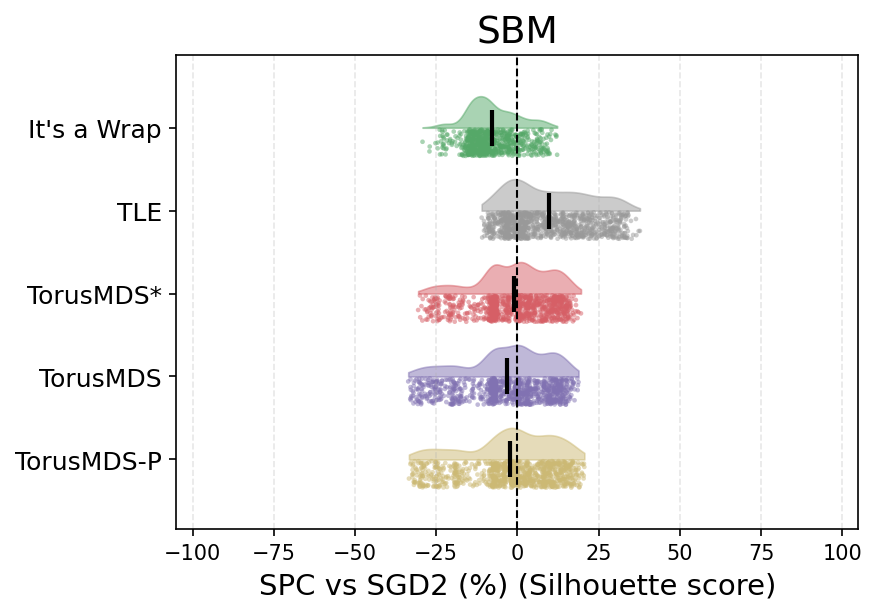}
    \includegraphics[width=0.32\linewidth]{figures/runtimes/all_normalized_runtime_scatter_comparison.png}
    \includegraphics[width=0.32\linewidth]{figures/wrap_variants/all_wraps_runtime_scatter.png}    

    \parbox[c]{0.32\linewidth}{\centering (a)}
    \parbox[c]{0.32\linewidth}{\centering (b)}
    \parbox[c]{0.32\linewidth}{\centering (c)}    
    
    \caption{(a) Per-instance SPC in silhouette score relative to \sgd\ on SBM graphs; positive values indicate better cluster separation. (b) Wall-clock runtime against vertex count across all graph classes. (c) Wall-clock runtime against vertex count for the TypeScript, Python, and Python+fast\_dist variants of \chen, and \tmds.}
    \label{fig:all-run-times}
\end{figure*}

\paragraph*{Metrics:}

\emph{Geodesic scale-normalized stress.} For \sgd\ drawings we use scale-normalized stress as described by Ahmed et al.~\cite{ahmed2024size}. 
For toroidal drawing algorithms, we measure:
\begin{equation}
\label{eq:geodesic-stress}
\sum_{i<j} \frac{1}{\delta_{ij}^2}  \left(d(X_i, X_j) - \delta_{ij}\right)^2,
\end{equation}
where $d(X_i, X_j)$ is the geodesic distance on the torus.
Uniformly scaling a torus preserves its shape but changes 
all geodesic distances; consequently, the torus size strongly affects the stress value. \chen\ uses a fixed-sized torus, while \tmds\ adapts the torus size during optimization. To compare \tmds\ and \chen\ fairly, we evaluate each drawing at its own stress-optimal torus size, found by closed-form computation (Appendix~\ref{app:exact-alpha-profiling}).

\rev{
\emph{Runtime.} We measure the end-to-end wall-clock time to compute the layout, measured as the number of milliseconds from data load to the final vertex positions. This includes all preprocessing. All-pairs shortest paths are computed by breadth-first search from every vertex using SciPy’s \texttt{csgraph} module.
}

\emph{Neighborhood preservation.} We include neighborhood preservation~\cite{martins2015explaining} 
as a sanity check. This is the average Jaccard similarity between each node's two-hop graph neighborhood and an equally sized set of nearest neighbors in the drawing.

\rev{
\emph{Silhouette score.} 
For SBM graphs (which have ground-truth communities), we measure how well a layout keeps vertices of the same community together and distinct from other communities. For this, we employ the classic silhouette score~\cite{rousseeuw1987silhouettes}, which requires only a notion of distance for a given embedding space and, as it relies on ratios of distances, is scale-invariant. 
For compatibility with prior work, we also compute the \emph{Cluster-distance score} described in Chen et al.~\cite{chen2021sa}; results are shown in Figure~\ref{fig:app-cluster-distance}.
}

\rev{
\emph{Readability Measures.}
We compute three standard readability measures, known to improve readability and task accuracy for Euclidean drawings: edge crossings, average angular resolution, and node resolution~\cite{DBLP:journals/vlc/Purchase02}. Each generalizes straightforwardly to the torus and is described in Appendix~\ref{app:additional-results}.
}

\begin{figure*}[ht]
    \centering
    \includegraphics[width=0.24\linewidth]{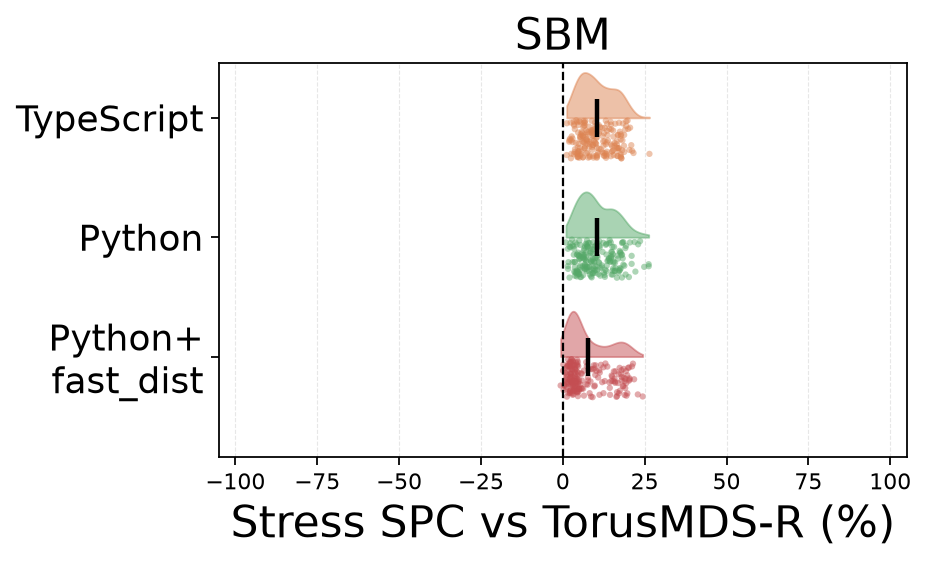}
    \includegraphics[width=0.24\linewidth]{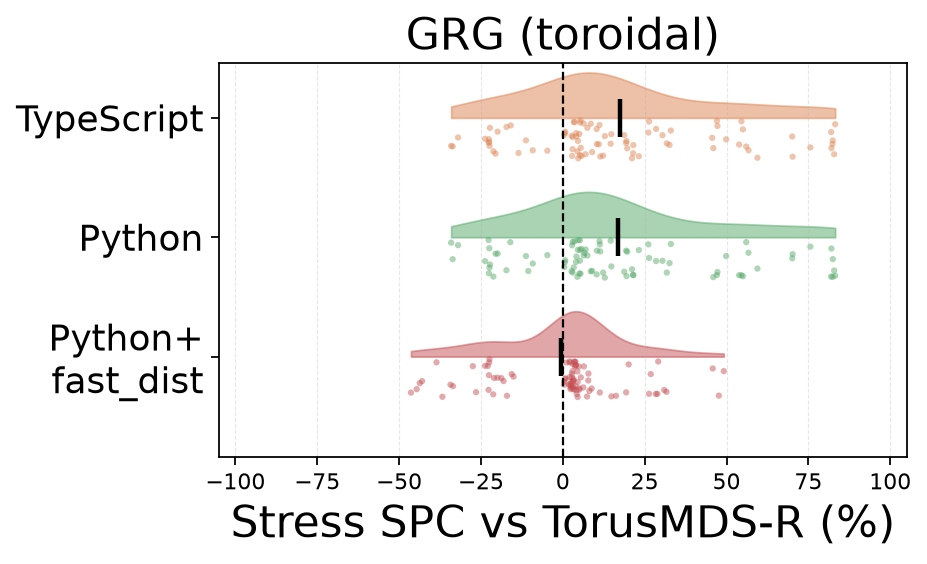}
    \includegraphics[width=0.24\linewidth]{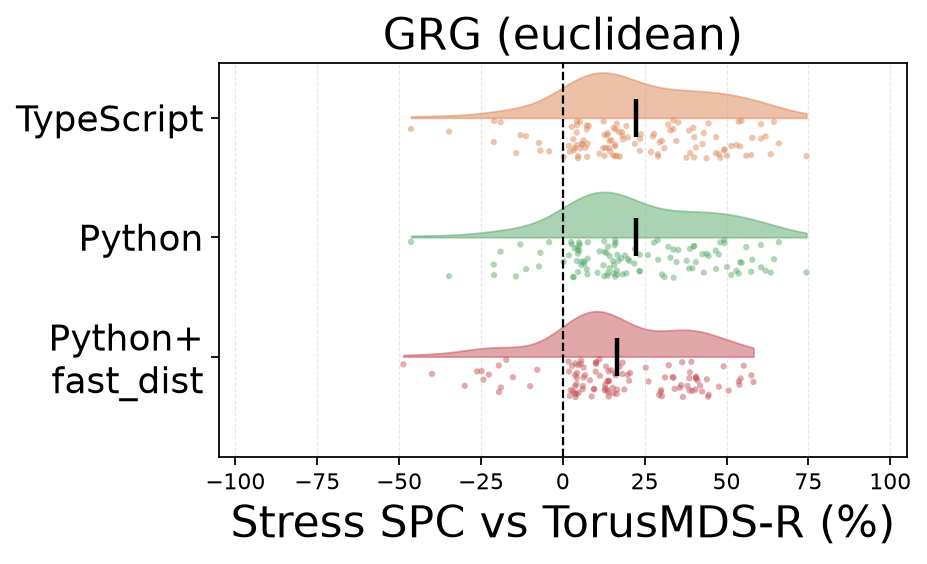}
    \includegraphics[width=0.24\linewidth]{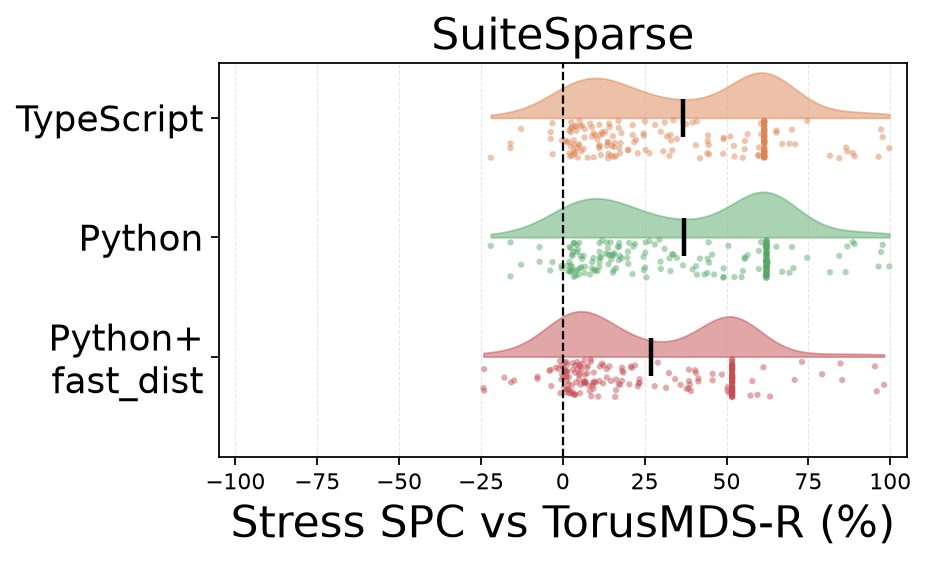}
    \caption{Per-instance SPC in geodesic normalized stress relative to \tmds\ for the TypeScript, Python, and Python+fast\_dist variants of \chen.
    Positive values indicate higher (worse) stress than \tmds.}
    \label{fig:wraps-stress}
\end{figure*}
\emph{Symmetric Percent Change (SPC).} Because graphs differ in size, structure, and difficulty, averaging raw metric values can obscure relative performance.
We therefore use SPC~\cite{wang2021deepgd,wang2023smartgd}, normalizing differences within each graph before averaging. For method A and baseline B, the SPC is defined as:
\[\text{mean SPC} = \frac{1}{m} \sum_{i=1}^m \frac{A_i - B_i}{\max(|A_i|, |B_i|)},\]
where $A_i$ and $B_i$ are the metric values on graph $i$, and $m$ is the number of compared graphs.
We call each graph's normalized difference its \emph{per-instance SPC} and the average across a collection its \emph{mean SPC}.
We report SPC as a percentage by multiplying by 100 and use Euclidean \sgd\ as the baseline unless stated otherwise.

\subsection{Drawings}
Example drawings are shown in Table~\ref{tab:drawings}, with additional examples in Appendix~\ref{app:drawings}. \rev{All drawings are depicted as they come from the optimizer, without any translation.} For SBM graphs with many blocks, \sgd\ produces dense, visually cluttered layouts, whereas the toroidal drawings reveal the cluster structure. For toroidal GRGs, the toroidal geometry of the data is recovered; notably, the parallelogram mode (\tmds---P), though free to learn any geometry, converges to a near-square torus matching the square torus on which the data was generated. On the SuiteSparse mesh, the toroidal structure is recovered only with \spectral\ and \smarttmds; the other toroidal drawings fail to unravel the second periodic direction.

\subsection{Quantitative Results}
Table~\ref{tab:spc_summary_stress} summarizes mean stress SPC for each collection. 
\tmds\ and its variants achieve lower stress than \chen\ across all collections and outperform \sgd\ on SBM and toroidal GRG, while \sgd\ remains better on Euclidean GRG.

\begin{figure*}[ht]
    \centering
    \includegraphics[trim={0 0.3cm 0 0},clip, width=\linewidth]{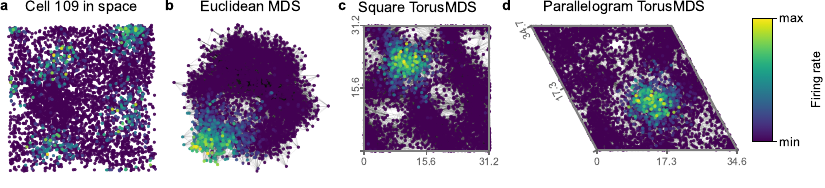}
    \caption{Grid-cell population activity at $n=4\,800$ time points~\cite{gardner2022toroidal}. Points represent time points, colored by the activity of grid cell 109. (a) The rat's position in the square open field. (b) Euclidean MDS. (c) Square \tmds. (d) \tmds\ with learned parallelogram geometry.
    The learned geometry of \partmds\ has an angle close to $\pi/3$, consistent with the expected hexagonal structure, and achieves lower stress than both Euclidean and square-torus embeddings.}
    \label{fig:grid_cells}
\end{figure*}

\paragraph*{Geodesic Normalized Stress:}
For each drawing, we compute Geodesic Normalized Stress, the optimization criterion of \tmds\ and \sgd.
\rev{
We plot the per-instance SPC as a distribution in Figure~\ref{fig:spc-dist} (top). For all SBM graphs, \spectral\ and all three \tmds\ variants have strictly lower stress than \sgd, and often lower than \chen. This is because each cluster in an SBM graph seeks to be roughly equidistant. This cannot be accomplished in the plane, but is achievable on the torus. The distribution for these graphs is tight, with \tmds\ consistently achieving $15\%$ lower stress than \sgd, likely due to their consistent structure. \partmds\ allows for geometries that support up to 7 equidistant points, so it is particularly well-suited for this dataset and achieves the lowest stress overall.
}

The GRG are split into two groups based on the geometry from which they are generated: toroidal or Euclidean. In the toroidal case, \spectral, \rev{and each of the \tmds\ variants} largely achieve lower stress than \sgd\ and \chen, with only a few outliers. In the Euclidean case, a sizable number of instances for \tmds\ are near \sgd\ in stress, indicating the instances that correctly learned a ``large enough'' torus to be approximately Euclidean. However, a nontrivial number have much larger stress. Overall, the stress is still lower than for \chen. The results for \spectral\ indicate an important caveat: \spectral\ assumes the data structure is toroidal; if it is not, the resulting embedding may be poor. 

Finally, the SuiteSparse graphs represent a real-world collection of graphs that includes both toroidal and nontoroidal structures. The mean SPC for \rev{each of the \tmds\ variants is near 0}, and the distributions indicate an approximate normal distribution around this, albeit with a heavy right tail. This indicates that there are indeed real datasets that benefit from toroidal geometry, at least in terms of distance preservation. The performance of \spectral\ is overall worse, but it captures the toroidal geometry of some instances.

\paragraph*{Neighborhood Preservation:}
Neighborhood preservation is included as a geometry-agnostic metric to assess whether \tmds\ sacrifices quality elsewhere while reducing stress. Figure~\ref{fig:spc-dist} (bottom) reports per-instance SPC against the \sgd\ baseline. Because neighborhood preservation closer to 1 is better, a positive SPC is favorable. The trends from the stress results hold. Compared to \sgd, \tmds\ achieves higher $NP$ for toroidal GRG, lower $NP$ for Euclidean GRG, parity on average for the SuiteSparse collection. \tmds\ is also at parity for SBM graphs; however, their two-hop neighborhoods contain nearly all vertices, making the score less sensitive to differences between layouts.

\rev{
\paragraph*{Cluster Preservation:}
Since ground-truth communities are only available for the SBM graphs, we compute the silhouette score on these instances only (Figure~\ref{fig:all-run-times} (a)). \spectral\ achieves the highest scores, followed by \tmds\ variants, then \chen. \spectral\ consistently improves over \sgd, while \tmds\ variants are very close on average and \chen\ decreases on average. As with stress, the torus gives each cluster room to sit roughly equidistant from the others, which is not possible in the plane.
\spectral\ separates communities best, in part because it does not directly optimize graph distances. Another large part of this advantage comes from degenerate placements: \spectral\ often maps vertices of the same community to nearly the same position, which raises the silhouette score but makes individual vertices hard to distinguish and increases stress relative to \tmds. \tmds\ thus trades some cluster separation for distance preservation, while maintaining silhouette scores close to \sgd.}

\rev{
\paragraph*{Readability Measures:}
For crossings (computed on graphs up to 1000 vertices), \tmds\ and variants improve over all other methods on SBM and toroidal GRG graphs. The average angular resolution is consistent with \sgd\ for all toroidal layouts. \tmds\ and variants improve over all other methods in node resolution for SBM and toroidal GRG graphs, but fall well below \sgd\ for the other data. Overall, readability measures confirm that \tmds\ and variants are best used when the underlying data has some toroidal structure; see detailed results in Appendix~\ref{app:additional-results}.
}

\paragraph*{Runtime:}
Figure~\ref{fig:all-run-times} reports wall-clock layout time against graph size $n$ for all algorithms. \rev{Although \spectral\ computes eigenvectors quickly, its total runtime also includes shortest-path computation and construction of the nearest-neighbor graph. These preprocessing steps can dominate runtime on large graphs.} For much of the range of graph sizes, \sgd\ is the fastest iterative method. Most of its code is implemented in C++, giving it an advantage for low-level operations. Our reimplementation of \chen\ is about an order of magnitude slower than \sgd, but is otherwise competitive. For \tmds, the underlying Numba JIT compiler imposes a minimum runtime of approximately $~0.8$ seconds. However, its lower time complexity means that it begins to outperform \chen\ around $n=1000$ and \sgd\ around $n=3750$.

\begin{table}
\caption{Mean SPC for stress relative to \sgd. Negative values indicate lower (better) stress. T-GRG and E-GRG denote toroidal and Euclidean geometric random graphs; SS denotes SuiteSparse.}
\label{tab:spc_summary_stress}
\centering
\begin{tabular}{lcccc}
\toprule
Method & SBM & T-GRG & E-GRG & SS \\
\midrule
\chen & 3.6 & -16.2 & 57.7 & 30.2 \\
\spectral & -10.8 & -35.2 & 73.9 & 37.4 \\
\smarttmds & -15.6 & -55.8 & 46.9 & 8.0 \\
\randtmds & -15.1 & -55.7 & 36.2 & 5.7 \\
\partmds & -17.4 & -52.6 & 37.5 & 6.5 \\
\bottomrule
\end{tabular}
\end{table}

\subsection{Impact of Fast Distance Computation}
\label{sec:fast-distance-comparison}

We test how much of \tmds's advantage comes from using geodesic distances during optimization. We replace only the distance rule in our Python reimplementation of \chen\ with the minimum-image calculation (\texttt{Python+fast\_dist}; Section~\ref{sec:distance-computation}), leaving the rest of the algorithm unchanged. We also include the original TypeScript implementation to validate the reimplementation and \tmds\ as a quality and runtime reference. Using the same graph-generation procedure as the main evaluation, we generate 200 SBM graphs and 200 GRG with at most 1000 vertices, and use the 200 smallest SuiteSparse graphs (at most 441 vertices).

The Python reimplementation closely matches the TypeScript reference in stress (Figure~\ref{fig:wraps-stress}). Replacing only the distance rule reduces mean stress SPC on every collection (Table~\ref{tab:spc_wraps_stress}), showing the benefit of aligning optimization with the geodesic distance used for evaluation. The largest improvement occurs on toroidal GRG, where the fast-distance variant reaches near parity with \tmds. On SBM, Euclidean GRG, and SuiteSparse, \tmds\ retains lower stress on average. Thus, geodesic distance computation explains part, but not all, of the full method's advantage.

Figure~\ref{fig:all-run-times} (c) separates the runtime effects of reimplementation and distance computation. The Python reimplementation is much faster than the TypeScript implementation. Minimum-image distances further reduce mean embedding time by $9\%$ on SBM and $29\%$ on SuiteSparse, with little change on GRG ($2\%$ lower). The speedup therefore depends on the graph family, but the stress improvement comes without a runtime penalty. Even against the fast-distance variant, \tmds\ becomes faster at approximately $850$ vertices in this experiment.

\begin{table}
\caption{Mean SPC for stress for the \chen\ variants.
Positive values indicate higher (worse) stress than \tmds.}
\label{tab:spc_wraps_stress}
\begin{tabular}{lcccc}
\toprule
\chen\ Method & SBM & T-GRG & E-GRG & SuiteSparse \\
\midrule
\texttt{TypeScript} & 10.4 & 17.3 & 22.5 & 36.7 \\
\texttt{Python} & 10.4 & 16.9 & 22.4 & 37.0 \\
\texttt{Python+fast\_dist} & 7.7 & -0.6 & 16.7 & 27.0 \\
\bottomrule
\end{tabular}
\end{table}

\section{Case Study}
The grid-cell dataset consists of population activity measurements from $d=149$ grid cells in the brain of a freely moving rat in an open square field. We obtained the publicly available data from Gardner et al.~\cite{gardner2022toroidal} and followed the preprocessing pipeline of Kohli et al.~\cite{kohli2024rats}, which extracts $n=4\,800$ time points for rat ``R'', day 1, module 2, and ends with PCA to six dimensions. We computed shortest paths on the 15-nearest-neighbor graph of this data.
Grid cells are known to fire in a spatially regular hexagonal pattern~\cite{hafting2005microstructure}; see Figure~\ref{fig:grid_cells}d. This pattern corresponds to a rhombic torus with angle $\pi/3$~\cite{gardner2022toroidal}.
\rev{Each of the three embedding methods was run with three seeds; we report means $\pm$ standard deviations across these three runs.}

The Euclidean MDS embedding managed to collapse the activity of the displayed sample cell from a grid to a single location (Figure~\ref{fig:grid_cells}b) but remained at high stress ($0.297 \pm 0.006$). The square toroidal MDS embedding also recovered the toroidal structure of the grid-cell population activity and placed time points at which the selected cell is activated nearby (Figure~\ref{fig:grid_cells}c). Its better fit to the underlying toroidal geometry led to lower stress ($0.235 \pm 0.002$). However, despite the relatively uniform spatial coverage, the square-torus embedding had noticeably uneven density. A likely reason is that grid cells fire in a hexagonal rather than a square spatial pattern. Indeed, when we freely learned the parallelogram geometry of the torus, we obtained a rhombic torus with angle $(0.34 \pm 0.00)\pi \approx \pi/3$, corresponding to the predicted hexagonal grid~\cite{hafting2005microstructure, gardner2022toroidal}. Both the resulting qualitative coverage and the stress value ($0.155 \pm 0.000$) improved substantially with this geometry~(Figure~\ref{fig:grid_cells}d).

This case study shows that \tmds\ can correctly recover the independently established hexagonal geometry without requiring prior knowledge of the torus angle, achieving lower stress than both Euclidean and square-torus embeddings.

\section{Discussion, Limitations, and Conclusions}
We presented \tmds, a framework for multidimensional scaling of graph data on the flat torus. 
Unlike prior approaches with fixed torus geometry, \tmds\ jointly optimizes geodesic stress and torus geometry, achieving lower stress than state-of-the-art Euclidean and toroidal methods on data with known toroidal topology. The grid-cell case study recovers independently established toroidal structure. Our efficient, scikit-learn-style implementation makes toroidal MDS available through a familiar interface.

We discuss several limitations. %
\rev{Our evaluation optimizes and measures geodesic stress, a distance-preservation criterion associated with human preference and some task performance in Euclidean drawings~\cite{mooney2025stress}. It is not clear, however, that this same benefit extends to toroidal drawings.
Prior work on toroidal visualization has shown that wrapping visualizations reduce clutter, making some tasks easier, but also potentially increase response time~\cite{DBLP:conf/chi/ChenD0BM22,DBLP:conf/chi/ChenDBM21}, which may indicate increased cognitive load. 
A user study pairing our layouts with those tasks is a natural next step.}

\tmds\ can represent any finite Euclidean layout on a sufficiently large torus. In practice, optimization can still converge to wrapped layouts with higher stress than the Euclidean baseline. On Euclidean geometric random graphs, a nontrivial fraction of instances converge to layouts that wrap unnecessarily and incur higher stress than the Euclidean baseline. We attribute this to local minima in which the optimizer commits to a small torus early; further optimization is another potential avenue for future work. 
\rev{All shown outputs are for untranslated results from the optimizer, but this likely affects readability. Determining a translation that is best for readability for a given drawing is left for future work.} 
These results support toroidal MDS as an effective option for drawing graphs with underlying periodic structure.

\acknowledgments{ %
Experiments presented in this work were carried out using the CIT-TUM-HN cluster at TUM Campus Heilbronn.
We thank Kun-Ting Chen for assistance in running and verifying the \chen\ algorithm.
}

\newpage

\bibliographystyle{abbrv-doi-narrow}

\bibliography{references}

\newpage

\ifdefined\combinedcompilation
    \clearpage

\appendix
\section*{Appendix}
\section{Details on the spectral initialization}
\label{app:details_spectral_init}
We address the issues of mixed eigenspaces in the case of aspect ratios near (inverses of) integers and the issue of harmonics via the following heuristics, which are inspired by the behavior of the eigenspectrum of the continuous flat torus. 

We note that for a continuous torus, the pairs of real eigenfunctions come in the form 
$$\cos(2\pi (n_0 x_0/r_0+ n_1 x_1/r_1)) \qquad \sin(2\pi (n_0 x_0/r_0+ n_1 x_1/r_1)).$$
Thus, for the pairs with $n_0 =1, n_1=0$ and $n_0=0, n_1=1$, we have
\begin{align}
    \cos(2\pi n_0 x_0/r_0) &\qquad \sin(2\pi n_0 x_0/r_0) \\
\cos(2\pi n_1 x_1/r_1) &\qquad \sin(2\pi n_1 x_1/r_1),
\end{align}
these pairs have (twice repeated) eigenvalues $\lambda_{1, 0}$ and $\lambda_{0,1}$, which are typically among the smallest eigenvalues, unless the aspect ratio is far from $1$.

Thus, we process pairs of eigenvalues in increasing size of their eigenvalues, keeping a reference list of pairs that correspond to the $n_0=1, n_1=0$ and the $n_0=0, n_1=1 $ setting. 

First, we discard the eigenvalue zero. Then, we group consecutive pairs of increasing eigenvalue into groups of four if their means $\lambda_2, \lambda_1$ do not differ by a relative tolerance of 
$$|\lambda_2-\lambda_1| / \lambda_1 > 0.2.$$
Then looping through the groups in increasing order of eigenvalue, we accept pairs of eigenvectors as fundamental directions, eliminate their harmonics from the list and from groups of 4 and split groups of four into the most plausible pairs.

In detail, for a pair of eigenvectors $u, v\in \R^n$, we compute its phase
$$ z = \frac{u + iv}{\|u + iv\|}.$$
To check if a pair is the $m$-th harmonic of a reference pair, we compute the following harmonic score between their phases
$$s = \frac{\max(|z^\top z_{ref}|, | z^\top \bar{z}_{ref}|)}{n}.$$
If $z$ is indeed a harmonic of the reference, then 
$$z_{ref} = e^{i \theta} \text{ and } z = e^{i (\pm m\theta+\psi)},$$
for some $\theta \in [0, 2\pi)^n$ and $\psi \in [0, 2\pi)$. The $\pm$ sign and $\psi$ are artifacts of the numerical solver. We take care of the sign by considering both conjugations of $z_{ref}$. Let us assume negative sign for now. Thus, $z^\top z_{ref} = ne^{i\psi}$ and $s=1$. We deem a pair a harmonic of the reference if $s > 0.75$ for some order $m$ between $1$ and $8$. The upper bound $8$ is a hyperparameter and allows us to correctly infer the geometry for aspect ratios in $[1/8, 8]$. 

If a pair is not a harmonic of previous reference directions, we add it to the list of references.

For each four-dimensional eigenspace, we test whether it contains a harmonic of an already identified reference direction. For each reference $z_{\mathrm{ref}}$ and harmonic order $m$, we project $\operatorname{Re}(z_{\mathrm{ref}}^m)$ and $\operatorname{Im}(z_{\mathrm{ref}}^m)$ onto the eigenspace and use the projection norm as a harmonic score. If the best score exceeds $0.75$, we split off the corresponding two-dimensional harmonic subspace. We then test the orthogonal complement in the same way and, if it does not match an existing harmonic, add it as a new reference.

If there are no harmonics in a four-dimensional eigenspace, we still need to disentangle the potentially mixed pairs of eigenvectors.
We assume that the eigenspace is the span of some vectors
$$u_0 =\cos(\theta),  u_1 = \sin(\theta), v_0=\cos(\theta'), v_1=\sin(\theta') \in \R^n,$$
for some $\theta, \theta'\in [0, 2\pi)^n$. Note that for the pairs $u= (u_0, u_1)$ and $v=(v_0, v_1)$ the row norms $\|u\|, \|v\| \in R^n$ are the constant vectors with entry $1$. If we pair other linear combinations in that 4D space, we get norms that vary more. Thus, we try to find two pairs of vectors in the 4D subspace such that $\Var(\|u\|) + \Var(\|v\|)$ is minimal. Both of these pairs get added to the reference list.

Note that this approach is a heuristic and strongly assumes that the graph is toroidal in the first place. It is applicable to any graph, but might lead to poor embeddings if the graph is not toroidal.

\section{Lagrange--Gauss-reduction}
\label{sec:lg-reduction}
If a basis $b_0, b_1$ is not Lagrange--Gauss-reduced, we perform the Lagrange--Gauss-reduction algorithm and track our steps to then also change the parametrization of the embedding points. As a result, we obtain an equivalent layout with the same toroidal geometry and the same pairwise distances between embedding points but for a reduced basis. 

The Gauss-reduction algorithm subtracts copies of the shorter basis-vector from the longer until the basis is reduced~\cite[Alg. 23]{galbraith2012mathematics}, similar to Euclid's algorithm for finding the greatest common divisor. Suppose that the old and new bases $B=(b_0, b_1)$, $B' = (b'_0, b'_1)$ are related by a change of basis matrix $U$ so that $B= B'U$. Since we parameterize points as the coordinates (modulo $1$) with respect to the basis, we also need to change them by 
$$p' = Up \text{ mod }1 \in [0, 1)^2.$$

\section{Exactness of the four-point check}

\label{sec:four-corners}

Here, we show the correctness of our four-point criterion for non-rectangular tori. Jiang et al \cite{jiang2009covering} contain this result as their Theorem 2.3 using an elementary proof. For the convenience of the reader, we include a more geometric proof in this appendix.

The key insight is that for a two-dimensional Lagrange--Gauss-reduced basis, the Voronoi cell of the lattice points have a particularly simple form \cite{conway1992low,bollauf2017communication}, which implies that the Voronoi cell is contained in the union of the four fundamental parallelograms incident to each lattice point.

Let $\Lat\subset\R^2$ be a full-rank lattice. Computing the flat-torus distance
$d_{\R^2/\Lat}(p,q)=\min_{\lambda\in\Lat}\| p-q-\lambda\|$ is an instance of
the closest vector problem (CVP) for $\Lat$ with target $p-q$. We show that after
lattice reduction this minimum is attained at one of only four explicitly determined
candidates, so that the exact distance is available in closed form.
 
Recall that a basis $\{b_0,b_1\}$ of $\Lat$ is \emph{Lagrange--Gauss reduced} iff
\begin{equation}
  \|b_0\|\le\|b_1\|
  \qquad\text{and}\qquad
  2\bigl|\ip{b_0}{b_1}\bigr|\le\|b_0\|^2 .
  \label{eq:reduced}
\end{equation}

CVP is invariant under rotations and under uniform scaling of $\R^2$, and $\Lat$ is unchanged by
replacing $b_0$ with $-b_0$. We may therefore fix once and for all the normal
form
\begin{gather}
  b_0=(1,0)^\top,\qquad b_1=(x,y)^\top,\notag\\
  \text{ with }\qquad
  0\le x\le\tfrac12,\qquad x^2+y^2\ge 1,\qquad y>0.
  \label{eq:normalform}
\end{gather}
The conditions ensure that the basis is reduced. 
The shear $x$ and the height $y$ are the two shape parameters of the
torus. Note for later use that
\begin{equation}
  y^2 \ge 1-x^2 \ge \tfrac34 .
  \label{eq:ybound}
\end{equation}
 
We write the Cartesian coordinates of a generic point $\tilde{p}$ of $\R^2$ as $(\tilde{p}_0,\tilde{p}_1)$, and
its \emph{basis coordinates} as $(p_0,p_1)$, so that
$\tilde{p}=p_0 b_0+p_1 b_1$. Since $b_0$ is horizontal and $b_1$ has second coordinate
$y$, the change of coordinates is
\begin{equation}
  p_1=\frac{\tilde{p}_1}{y},\qquad p_0=\tilde{p}_0-xp_1 .
  \label{eq:basiscoords}
\end{equation}
Let
$V:=\{p\in\R^2\mid \| p\|\le\| p-\lambda\| \forall\lambda\in\Lat\}$
be the Voronoi cell at the origin.

Let $\Rel(\Lat)$ be the set of
Voronoi-relevant vectors, i.e. those $v\in\Lat\setminus\{0\}$ whose bisector
$\{p:\ip{p}{v}=\frac12\ip{v}{v}\}$ meets $V$ in a facet.

\begin{lemma}[Voronoi relevant vectors]
\label{lem:relevant}
For a Lagrange--Gauss reduced basis $B=(b_0, b_1)$ \eqref{eq:normalform} with $x>0$ we have
\[
  \Rel(\Lat)=\{\pm b_0, \pm b_1, \pm(b_1-b_0)\}.
\]

\end{lemma}
 
\begin{proof}
This is \cite[Lem.~1]{bollauf2017communication}.
\end{proof}
 
\begin{lemma}[Voronoi cell vertices]
\label{lem:vertices}
For Lagrange--Gauss reduced basis $b_0=(1,0)^\top, b_1=(x,y)^\top$ \eqref{eq:normalform}, the Voronoi cell $V$ is the convex hull of 
\begin{align}
  w_1&=\Bigl(\tfrac12, \tfrac{x^2+y^2-x}{2y}\Bigr)^\top,\\
  w_2&=\Bigl(-\tfrac12, \tfrac{x^2+y^2-x}{2y}\Bigr)^\top,\\
  w_3&=\Bigl(\tfrac{2x-1}{2}, \tfrac{y^2-x^2+x}{2y}\Bigr)^\top
  \label{eq:vertices}
\end{align}
and their negatives.
\end{lemma}
 
\begin{proof}
These are the vertices computed in the proof of \cite[Thm.~1]{bollauf2017communication}.\footnote{%
The third vertex is printed in \cite{bollauf2017communication} with denominator $2$ rather than $2y$ in
its second coordinate.}
\end{proof}

\begin{lemma}[coefficient bounds]
\label{lem:box}
In the setup of Lemma~\ref{lem:vertices}, put
\begin{equation}
  u:=\frac{x-x^2}{2y^2} \ge 0,\qquad c:=x\Bigl(\tfrac12-u\Bigr) \ge 0 .
  \label{eq:uc}
\end{equation}
Then $0\le u\le\frac16$ and $0\le c<\frac14$, and the basis coordinates of the
vertices in Lemma~\ref{lem:vertices} are
\begin{align}
\label{eq:vertexcoords}
  w_1&=B\Bigl(\tfrac12-c, \tfrac12-u\Bigr)^\top,\notag \\
  w_2&=B\Bigl(-\tfrac12-c, \tfrac12-u\Bigr)^\top,\\
  w_3&=B\Bigl(-\tfrac12+c, \tfrac12+u\Bigr)^\top.\notag
\end{align}
Consequently,
\begin{equation}
  V \subseteq \bigl\{p_0 b_0+p_1 b_1\mid |p_0|\le\tfrac34, |p_1|\le\tfrac23\bigr\}.
  \label{eq:boxincl}
\end{equation}
\end{lemma}
 
\begin{proof}
Apply the base-change \eqref{eq:basiscoords}. For $w_1$ and $w_2$ the $b_1$-coordinate is
\[
  \frac{x^2+y^2-x}{2y^2}=\frac12+\frac{x^2-x}{2y^2}=\frac12-u,
\]
and for $w_3$ it is $\frac{y^2-x^2+x}{2y^2}=\frac12+u$. Again by \eqref{eq:basiscoords}, the $b_0$-coordinates then become
\begin{gather}
    \tfrac12-x\bigl(\tfrac12-u\bigr)\\
    -\tfrac12-x\bigl(\tfrac12-u\bigr)\\
    -\tfrac12+x\bigl(\tfrac12-u\bigr)
\end{gather}
for $w_1$, $w_2$, and $w_3$.
 
For the bounds, \eqref{eq:ybound} gives $y^2\ge(1-x)(1+x)$, hence
\begin{equation}
  u=\frac{x(1-x)}{2y^2} \le \frac{x(1-x)}{2(1-x)(1+x)}=\frac{x}{2(1+x)} \le \frac16.
  \label{eq:ubound}
\end{equation}
The last step holds because $x\mapsto x/(2(1+x))$ is increasing on $[0,\frac12]$ with value
$\frac16$ at $x=\frac12$. Therefore $\frac12-u\in[\frac13,\frac12]$. 

For $c$ we consider $x=0$ separately. If $x=0$ then $c=0$, while if $x>0$ then $u>0$ and hence
$c=x(\frac12-u)<\frac x2\le\frac14$. Thus $0\le c<\frac14$ in all cases.
 
Together, the $b_1$-coordinate is in $[\frac13,\frac23]$ at all three vertices. The absolute $b_0$-coordinate is at most $\frac34$.
As $V$ is the convex hull of $\pm w_1, \pm w_2, \pm w_3$, this implies \eqref{eq:boxincl}.
\end{proof}
 Nguyen et al~\cite{nguyen2009low} contain the last statement of Lemma~\ref{lem:box} as Theorem 2.3.2 (1). However, they do not provide a proof for it.

Now, we define the region of four closed fundamental parallelograms of the basis $(b_0, b_1)$ having the origin as a vertex
$$Q:=\bigl\{p_0 b_0+p_1 b_1\mid |p_0| \leq 1, |p_1|\leq 1\bigr\}
$$

\begin{proposition}
\label{prop:fourparallelograms}
If $b_0=(1,0)^\top$ and $b_1 = (x, y)^\top$ with $x\geq 0$ is a Lagrange--Gauss reduced basis~\eqref{eq:normalform}, then
\[
  V \subsetneq  Q
  =\bigl\{p_0 b_0+p_1 b_1: |p_0|\le1, |p_1|\le1\bigr\}.
\]
\end{proposition}
 
\begin{proof}
Immediate from \eqref{eq:boxincl} together with $\frac34<1$ and $\frac23<1$.
\end{proof}
  
\begin{corollary}[four candidates suffice]
\label{cor:fourpoints}
Let $\{b_0,b_1\}$ satisfy \eqref{eq:normalform} and let
$z=sb_0+tb_1\in\R^2$. Then
\[
  \min_{\lambda\in\Lat}\| z-\lambda\|
  \;=\;
  \min_{\substack{m\in\{\lfloor s\rfloor,\lceil s\rceil\}\\
            n\in\{\lfloor t\rfloor,\lceil t\rceil\}}}
  \bigl\| z-mb_0-nb_1\bigr\| ,
\]
a minimum over at most four candidates, namely the vertices of the fundamental
parallelogram 
$$\lfloor s\rfloor b_0+\lfloor t\rfloor b_1 + \{p_0b_0 + p_1b_1 \mid p_0, p_1\in[0,1]\}$$ containing $z$.
\end{corollary}
 
\begin{proof}
Let $\lambda=mb_0+nb_1\in\Lat$ be any closest lattice point to $z$. By definition
of the Voronoi cell, we have $z-\lambda\in V$, and the basis coordinates of $z-\lambda$ are
$(s-m,\,t-n)$. Proposition~\ref{prop:fourparallelograms} gives
\[
  |s-m|\le\tfrac34<1,\qquad |t-n|\le\tfrac23<1 .
\]
If $s\in\Z$ then $|s-m|<1$ with $m\in\Z$ forces $m=s=\lfloor s\rfloor=\lceil s\rceil$;
otherwise $s-1<m<s+1$ forces $m\in\{\lfloor s\rfloor,\lceil s\rceil\}$. The same
argument applies to $n$. Hence, every closest lattice point lies in the stated
four-element candidate set, and the minimum over that set equals the global minimum.
\end{proof}
 
\begin{corollary}[torus distance]
\label{cor:torusdist}
For $p,q$ in the flat torus $\R^2/\Lat$, writing $p-q=sb_0+tb_1 + \Lambda$,
\begin{align}
  d_{\R^2/\Lat}(p,q)
  &=\min_{\substack{m\in\{\lfloor s\rfloor,\lceil s\rceil\}\\
            n\in\{\lfloor t\rfloor,\lceil t\rceil\}}}
  \bigl\| (s-m)b_0+(t-n)b_1\bigr\|\\
  &=\min_{\substack{m\in\{0, \sign(f(s))\}\\
            n\in\{0, \sign(f(t))\}}}
  \bigl\| (f(s)-m)b_0+(f(t)-n)b_1\bigr\|.
\end{align}
\end{corollary}
\begin{proof}
    The first part is Corollary~\ref{cor:fourpoints} applied to $z=p-q$. The second part holds because
    translating by the integer $s - f(s)\in \Z$ does not change the point on the torus and 
    $$\{\lfloor f(s)\rfloor,\lceil f(s)\rceil\}=\{0, \sign(f(s))\}$$ and similarly for $t$.
\end{proof}

\section{Exact profiling of the global torus scale}
\label{app:exact-alpha-profiling}
For the normalized geodesic stress in Eq.~\ref{eq:geodesic-stress}, fix the toroidal layout and torus shape, and let $d(X_i,X_j)$ denote the geodesic distance between layout positions $X_i$ and $X_j$ \rev{computed with the basis $B$ evaluated at $\alpha=1$}. Uniformly scaling this unit-scale lattice basis by $\alpha>0$ scales every geodesic distance by the same factor. Thus the stress becomes
\begin{equation}
    \sigma(\alpha) = \sum_{i<j} \frac{1}{\delta_{ij}^2}
        \left(\alpha d(X_i,X_j)-\delta_{ij}\right)^2.
\end{equation}
Here $\delta_{ij}$ is the input graph distance. Although computing $d(X_i,X_j)$ requires the geodesic-distance procedure on the torus, profiling the remaining global scale has the following closed-form solution
\begin{equation}
    \alpha^* =
    \frac{\sum_{i<j} d(X_i,X_j)/\delta_{ij}}
         {\sum_{i<j} d(X_i,X_j)^2/\delta_{ij}^2}.
\end{equation}
We compute $d(X_i,X_j)$ with the exact geodesic-distance procedure from Section~\ref{sec:distance-computation}, then evaluate the drawing using $\sigma(\alpha^*)$. This profiles out only uniform scale: the layout positions and the torus shape, including aspect ratio and shear where applicable, remain fixed.

\rev{
\section{Additional Experimental Results}
\label{app:additional-results}

\paragraph*{Silhouette Score}
For SBM graphs (which have ground-truth communities), we measure how well a layout keeps vertices of the same community together and distinct from other communities. For this, we employ the classic silhouette score, which requires only a notion of distance for a given embedding space and, as it relies on ratios of distances, is scale-invariant. 
For each vertex $i$, let $C(i)$ denote the community containing it and
\begin{equation}
  a(i) = \frac{1}{|C(i)|-1} \sum_{j \in C(i),\, j \neq i} d(X_i,X_j)
\end{equation}
be its mean distance to the other vertices of its own community, and let
\begin{equation}
  b(i) = \min_{C' \neq C(i)} \frac{1}{|C'|} \sum_{j \in C'} d(X_i,X_j)
\end{equation}
be its mean distance to the nearest other community. The silhouette of $i$ is $s(i) = \bigl(b(i) - a(i)\bigr) / \max (a(i), b(i))$, and we report the mean over all vertices~\cite{rousseeuw1987silhouettes}. Values range from $-1$ to $1$; higher values indicate that communities are compact and well-separated.

\paragraph*{Crossings}
We count proper intersections between nonadjacent shortest-geodesic edges, including intersections across periodic boundaries. Negative SPC indicates fewer crossings.
We compute exact crossing counts only for graphs with at most $1000$ vertices; larger graphs are excluded from this comparison.

Figure~\ref{fig:app-additional} (top) shows consistent and strong crossing reductions on SBM graphs, with larger improvements for the \tmds\ variants than for \chen\ and \spectral. The \tmds\ variants also reduce crossings on most toroidal GRG, although the distributions are broader.
For Euclidean GRG, \chen\ performs similarly to \sgd, whereas the other methods generally introduce more crossings, consistent with their poorer stress results.

On SuiteSparse, all methods produce substantially fewer crossings on some instances and more on others.
A possible reason for this is that the SuiteSparse dataset contains graphs with both toroidal and non-toroidal geometry.
On average, \chen\ reduces crossings, \spectral\ increases them, and the \tmds\ variants show small reductions.

\begin{figure*}[tbp]
    \centering
    \includegraphics[width=0.24\linewidth]{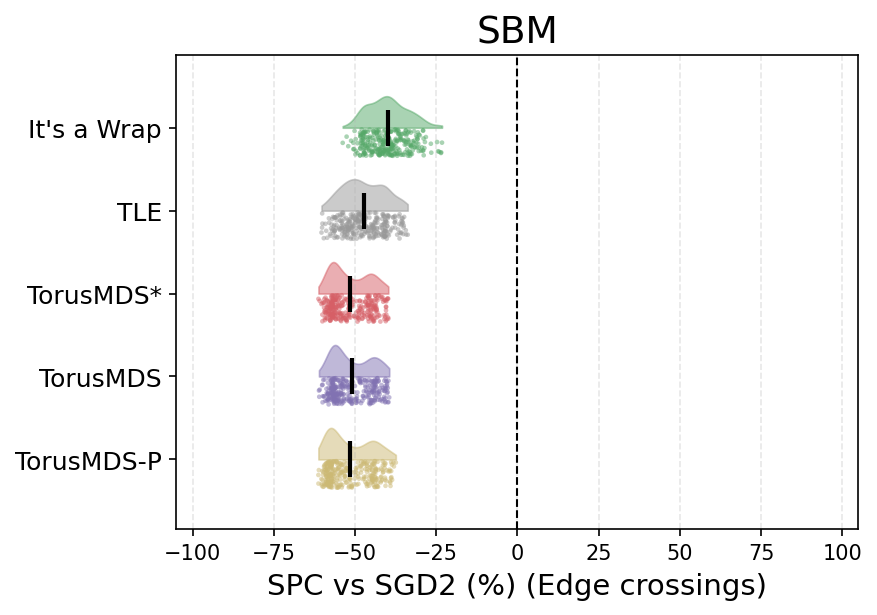}
    \includegraphics[width=0.24\linewidth]{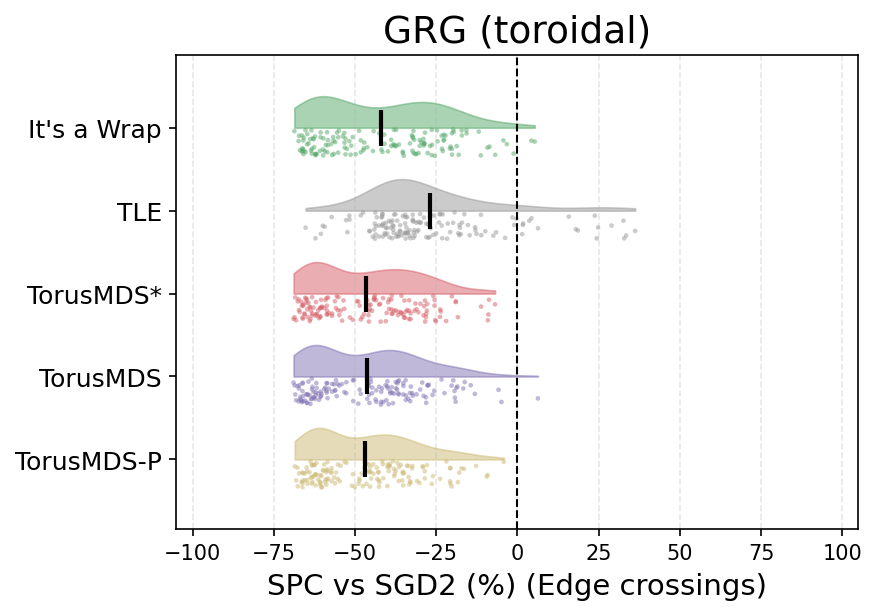}
    \includegraphics[width=0.24\linewidth]{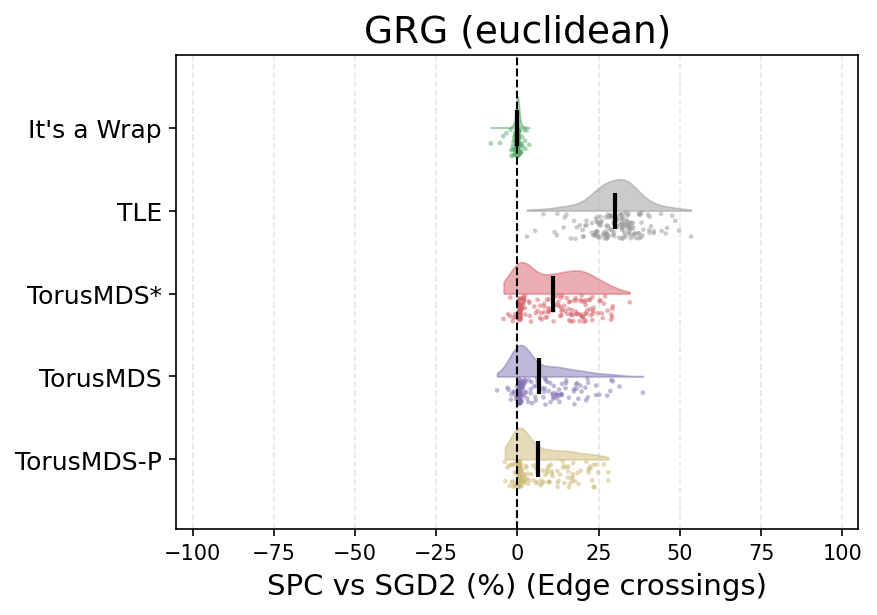}
    \includegraphics[width=0.24\linewidth]{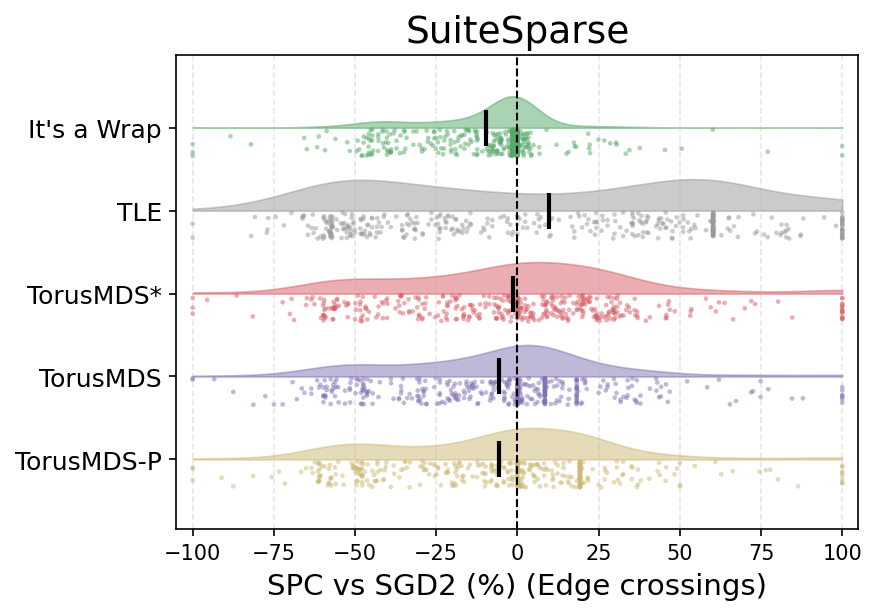}

    \includegraphics[width=0.24\linewidth]{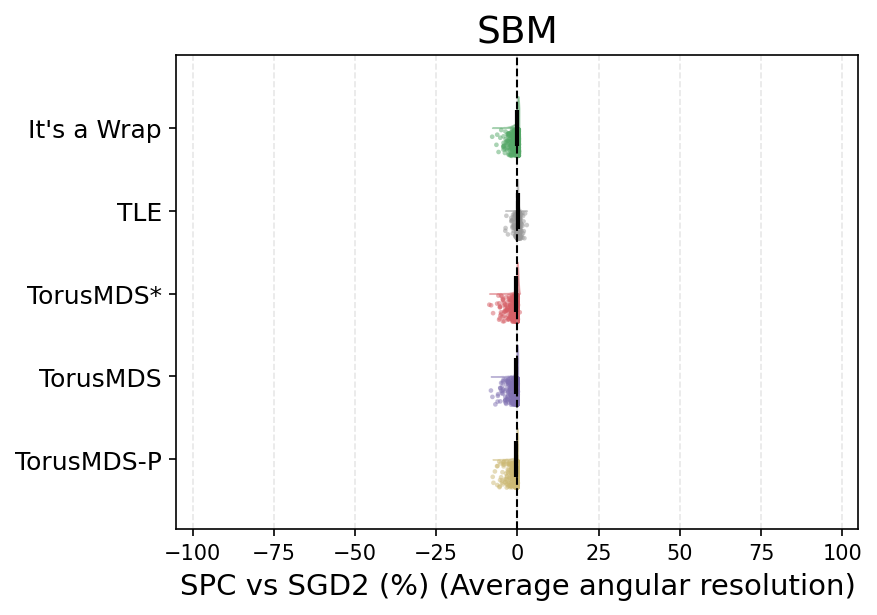}
    \includegraphics[width=0.24\linewidth]{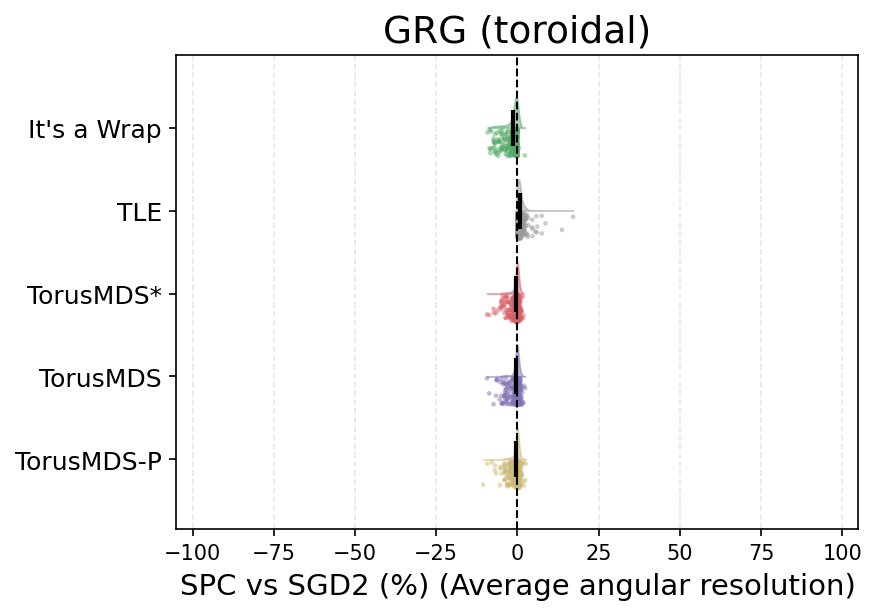}
    \includegraphics[width=0.24\linewidth]{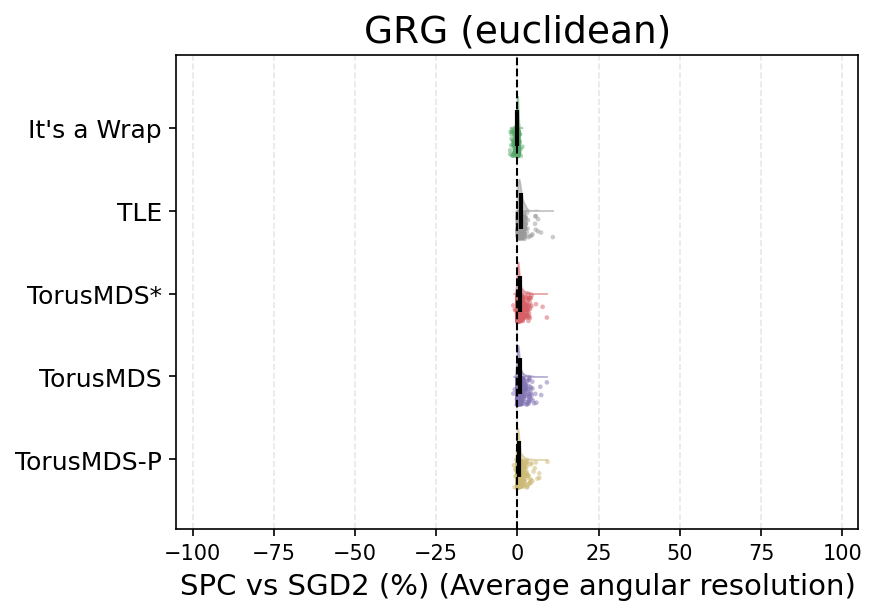}
    \includegraphics[width=0.24\linewidth]{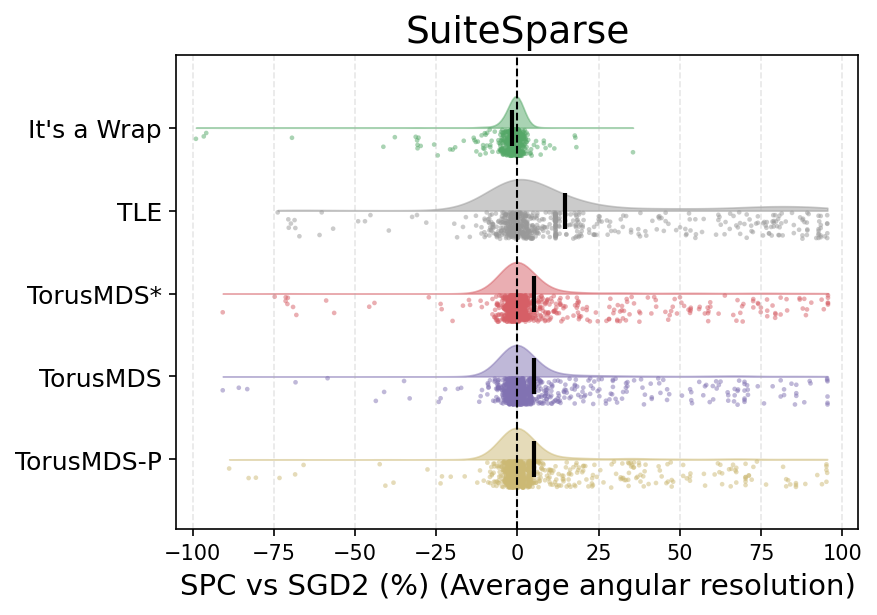}

    \includegraphics[width=0.24\linewidth]{figures/SPC/combined_spc_raincloud_node_resolution_sbm.png}
    \includegraphics[width=0.24\linewidth]{figures/SPC/combined_spc_raincloud_node_resolution_grg_toroidal.png}    
    \includegraphics[width=0.24\linewidth]{figures/SPC/combined_spc_raincloud_node_resolution_grg_euclidean.png}
    \includegraphics[width=0.24\linewidth]{figures/SPC/combined_spc_raincloud_node_resolution_suitesparse.png}      

    \caption{Per-instance SPC relative to \sgd\ in edge crossings (top), angular deviation (middle), and node resolution (bottom). Negative values indicate fewer crossings and better angular spacing; positive values indicate better node resolution. Black markers show mean SPC.}

    \label{fig:app-additional}
\end{figure*}

\paragraph*{Average Angular Resolution}
For each vertex $v$ of degree $k_v\geq 2$, we measure the deviation of its smallest incident angle $\phi_v$ from the ideal equal spacing $360^\circ/k_v$:
\[
    \frac{|360^\circ/k_v-\phi_v|}{360^\circ/k_v}.
\]
On the torus, angles use shortest-geodesic edge directions.
We average over all vertices, with degrees below two contributing zero.
The score measures deviation, so negative SPC is favorable.

Figure~\ref{fig:app-additional} (middle) shows little change in angular deviation relative to \sgd\ for most graphs. Even on SuiteSparse, most instances remain close to \sgd, although some have much larger deviations, particularly for \spectral.
For SBM graphs, edges to the same community may have similar directions; similarly for GRG, recovering the original geometry can place a node's nearest neighbors close together.
Both can produce small minimum angles, producing large deviations and limiting differences between layouts.

\paragraph*{Node Resolution} Node resolution is the smallest pairwise vertex distance divided by the largest, regardless of whether the vertices are connected:
\[
\frac{\min_{i<j} d(X_i, X_j)}{\max_{i<j} d(X_i, X_j)}.
\]
Higher values indicate better separation of the closest vertices relative to the drawing's diameter, so positive SPC is favorable.

Figure~\ref{fig:app-additional} (bottom) shows positive mean SPC for all \tmds\ variants on SBM and toroidal GRG, although individual instances vary widely. \paralleltmds\ has the largest mean improvement on SBM, while the variants behave similarly on toroidal GRG. On Euclidean GRG and SuiteSparse, all methods have negative mean SPC, with \chen\ remaining closer to \sgd.

\spectral\ has the largest average decrease on every collection. For SBM, this is consistent with its nearly coincident placements within communities, which improve silhouette scores but reduce node resolution.

\paragraph*{Cluster Distance}

On SBM graphs, we additionally evaluate the signed convex-hull distance of Chen et al.~\cite{chen2021sa}.
For each pair of clusters, positive values indicate a positive distance between the convex hulls, while negative values indicate how much the hulls overlap.
For toroidal layouts, we use a reduced lattice basis, unwrap each cluster at the largest empty gap in each lattice coordinate, and translate its bounding-box center into the fundamental cell before constructing its convex hull
We then take the minimum signed distance over neighboring periodic images.
Euclidean layouts use ordinary convex hulls without periodic copies.

The cluster distance metric reports the average of these values over all pairs of clusters.
Since the metric is distance-based and thus not scale-invariant, we normalize by mean edge length.
Because the score can be positive or negative, we use direct differences rather than SPC to avoid interpreting sign changes as relative percentage changes. We report per-instance differences in the normalized score (method minus \sgd), so positive differences indicate better separation.

Figure~\ref{fig:app-cluster-distance} shows negative mean differences for all methods.
The average decrease is largest for \chen\ and \spectral, while the \tmds\ variants show smaller decreases.
\smarttmds\ is closest to \sgd\ on average, followed by \paralleltmds\ and \randtmds\ with similar mean differences.
The \tmds\ variants are also better than \sgd\ on many instances, whereas \chen\ improves on fewer instances.

These results differ from the silhouette scores, particularly for \spectral.
Unlike silhouette, cluster distance depends only on the outermost vertices of each cluster and on how the cluster is unwrapped.
Therefore, a few vertices can cause the hulls to overlap even when most vertices are close to their own cluster and far from others.

\begin{figure}[htb]
    \centering
    \includegraphics[width=\linewidth]{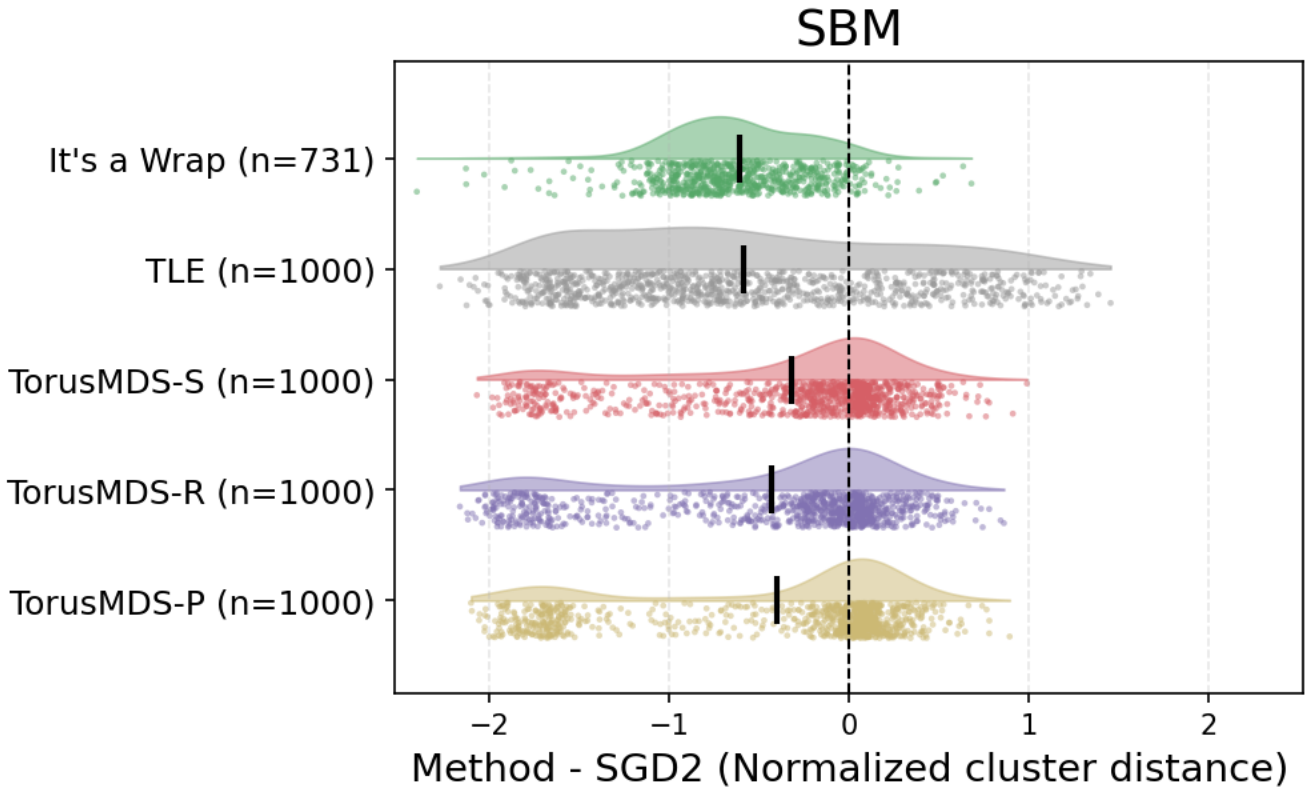}
    \caption{Per-instance difference relative to \sgd\ in cluster distance normalized by mean edge length on SBM graphs. Positive values indicate higher (better) signed separation. Black markers show the mean difference.}
    \label{fig:app-cluster-distance}
\end{figure}
}

\section{Additional Example Drawings}
\label{app:drawings}

See Table~\ref{tab:drawings-app} for example drawings of further graphs from the benchmark dataset.

\begin{table*}[h!]
\setlength{\tabcolsep}{0pt}
\centering
\renewcommand{\arraystretch}{0.}
\caption{Additional example drawings produced by each algorithm on benchmark instances. Opposite sides are identified in toroidal drawings. Edge colors indicate compression (red), matched length (green), and stretching (blue).}
\label{tab:drawings-app}
\begin{tabular}{lc|ccccc}
\toprule
 & \sgd & \chen & \spectral & \smarttmds & \randtmds & \paralleltmds \\
\midrule
\parbox{2cm}{SBM\\ 6 blocks\\ $|V|=2564$} & \parbox{2.2cm}{\centering \includegraphics[width=2.2cm]{figures/drawings/SBM_k6_n2564_s_gd2.png}} & \parbox{2.2cm}{\centering \includegraphics[width=2.2cm]{figures/drawings/SBM_k6_n2564_wrap_python.png}} & \parbox{2.2cm}{\centering \includegraphics[width=2.2cm]{figures/drawings/SBM_k6_n2564_TorusMDS_spectral_init.png}} & \parbox{2.2cm}{\centering \includegraphics[width=2.2cm]{figures/drawings/SBM_k6_n2564_TorusMDS_smart_1x_scale2.png}} & \parbox{2.2cm}{\centering \includegraphics[width=2.2cm]{figures/drawings/SBM_k6_n2564_TorusMDS_random_1x_scale2.png}} & \parbox{2.2cm}{\centering \includegraphics[width=2.2cm]{figures/drawings/SBM_k6_n2564_TorusMDS_parallelogram.png}} \\
\parbox{2cm}{Toroidal GRG\\$|V|=1179$} & \parbox{2.2cm}{\centering \includegraphics[width=2.2cm]{figures/drawings/tgrg_n1179_s_gd2.png}} & \parbox{2.2cm}{\centering \includegraphics[width=2.2cm]{figures/drawings/tgrg_n1179_wrap_python.png}} & \parbox{2.2cm}{\centering \includegraphics[width=2.2cm]{figures/drawings/tgrg_n1179_TorusMDS_spectral_init.png}} & \parbox{2.2cm}{\centering \includegraphics[width=2.2cm]{figures/drawings/tgrg_n1179_TorusMDS_smart_1x_scale2.png}} & \parbox{2.2cm}{\centering \includegraphics[width=2.2cm]{figures/drawings/tgrg_n1179_TorusMDS_random_1x_scale2.png}} & \parbox{2.2cm}{\centering \includegraphics[width=2.2cm]{figures/drawings/tgrg_n1179_TorusMDS_parallelogram.png}} \\
\parbox{2cm}{SuiteSparse\\can\_229\\$|V|=229$} & \parbox{2.2cm}{\centering \includegraphics[width=2.2cm]{figures/drawings/exp_366_s_gd2.png}} & \parbox{2.2cm}{\centering \includegraphics[width=2.2cm]{figures/drawings/exp_366_wrap_python.png}} & \parbox{2.2cm}{\centering \includegraphics[width=2.2cm]{figures/drawings/exp_366_TorusMDS_spectral_init.png}} & \parbox{2.2cm}{\centering \includegraphics[width=2.2cm]{figures/drawings/exp_366_TorusMDS_smart_1x_scale2.png}} & \parbox{2.2cm}{\centering \includegraphics[width=2.2cm]{figures/drawings/exp_366_TorusMDS_random_1x_scale2.png}} & \parbox{2.2cm}{\centering \includegraphics[width=2.2cm]{figures/drawings/exp_366_TorusMDS_parallelogram.png}} \\
\parbox{2cm}{SuiteSparse\\oscil\_dcop\_40\\$|V|=426$} & \parbox{2.2cm}{\centering \includegraphics[width=2.2cm]{figures/drawings/exp_240_s_gd2.png}} & \parbox{2.2cm}{\centering \includegraphics[width=2.2cm]{figures/drawings/exp_240_wrap_python.png}} & \parbox{2.2cm}{\centering \includegraphics[width=2.2cm]{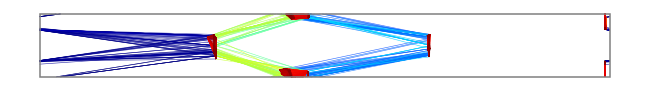}} & \parbox{2.2cm}{\centering \includegraphics[width=2.2cm]{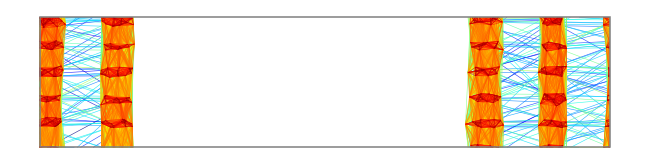}} & \parbox{2.2cm}{\centering \includegraphics[width=2.2cm]{figures/drawings/exp_240_TorusMDS_random_1x_scale2.png}} & \parbox{2.2cm}{\centering \includegraphics[width=2.2cm]{figures/drawings/exp_240_TorusMDS_parallelogram.png}} \\
\parbox{2cm}{SuiteSparse\\ex29\\$|V|=2691$} & \parbox{2.2cm}{\centering \includegraphics[width=2.2cm]{figures/drawings/exp_275_s_gd2.png}} & \parbox{2.2cm}{\centering \includegraphics[width=2.2cm]{figures/drawings/exp_275_wrap_python.png}} & \parbox{2.2cm}{\centering \includegraphics[width=2.2cm]{figures/drawings/exp_275_TorusMDS_spectral_init.png}} & \parbox{2.2cm}{\centering \includegraphics[width=2.2cm]{figures/drawings/exp_275_TorusMDS_smart_1x_scale2.png}} & \parbox{2.2cm}{\centering \includegraphics[width=2.2cm]{figures/drawings/exp_275_TorusMDS_random_1x_scale2.png}} & \parbox{2.2cm}{\centering \includegraphics[width=2.2cm]{figures/drawings/exp_275_TorusMDS_parallelogram.png}} \\
\parbox{2cm}{SuiteSparse\\rdb450\\$|V|=450$} & \parbox{2.2cm}{\centering \includegraphics[width=2.2cm]{figures/drawings/exp_41_s_gd2.png}} & \parbox{2.2cm}{\centering \includegraphics[width=2.2cm]{figures/drawings/exp_41_wrap_python.png}} & \parbox{2.2cm}{\centering \includegraphics[width=2.2cm]{figures/drawings/exp_41_TorusMDS_spectral_init.png}} & \parbox{2.2cm}{\centering \includegraphics[width=2.2cm]{figures/drawings/exp_41_TorusMDS_smart_1x_scale2.png}} & \parbox{2.2cm}{\centering \includegraphics[width=2.2cm]{figures/drawings/exp_41_TorusMDS_random_1x_scale2.png}} & \parbox{2.2cm}{\centering \includegraphics[width=2.2cm]{figures/drawings/exp_41_TorusMDS_parallelogram.png}} \\
\bottomrule
\end{tabular}
\end{table*}

\ifdefined\combinedcompilation
\else
    \bibliographystyle{abbrv-doi-hyperref-narrow} 
    \bibliography{references}
\fi

\else
\fi
\end{document}